\documentclass[10pt,twocolumn,letterpaper]{article}

\usepackage[pagenumbers]{cvpr}

\usepackage{pifont} 

\usepackage{multirow}
\usepackage{colortbl} \usepackage{arydshln}
\definecolor{bestgreen}{HTML}{DDF2DD}
\definecolor{secondyellow}{HTML}{FFF6CC}
\definecolor{refgray}{HTML}{EEEEEE}
\definecolor{resgroup}{HTML}{6699DC}
\definecolor{attngroup}{HTML}{F2AAA0}
\definecolor{jointgroup}{HTML}{C1E7B6}
\newcommand{\best}[1]{\cellcolor{bestgreen}\textbf{#1}}
\newcommand{\second}[1]{\cellcolor{secondyellow}\underline{#1}}
\DeclareRobustCommand{\bestmark}[1]{{\setlength{\fboxsep}{1pt}\colorbox{bestgreen}{\textbf{#1}}}}
\DeclareRobustCommand{\resmark}[1]{{\setlength{\fboxsep}{1pt}\colorbox{resgroup}{#1}}}
\DeclareRobustCommand{\attnmark}[1]{{\setlength{\fboxsep}{1pt}\colorbox{attngroup}{#1}}}
\DeclareRobustCommand{\jointmark}[1]{{\setlength{\fboxsep}{1pt}\colorbox{jointgroup}{#1}}}
\DeclareRobustCommand{\secondmark}[1]{{\setlength{\fboxsep}{1pt}\colorbox{secondyellow}{\underline{#1}}}}

\usepackage{afterpage}

\usepackage{amsthm}
\usepackage[normalem]{ulem} 
\newtheoremstyle{propositionstyle}
  {\topsep}{\topsep}{\itshape}{}{\bfseries}{:}{.5em}{\thmname{#1}\thmnumber{ #2}\thmnote{\bfseries\space(#3)}}
\theoremstyle{propositionstyle}
\newtheorem*{proposition}{Proposition}
\newtheorem*{corollary}{Corollary}

\usepackage{titletoc}
 
\definecolor{cvprblue}{rgb}{0.21,0.49,0.74}
\usepackage[pagebackref,breaklinks,colorlinks,allcolors=cvprblue]{hyperref}

\def\confName{CVPR}
\def\confYear{2027}

\title{Coarse-to-Sparse Diffusion for Efficient Image and Video Generation}

\author{Howard Xiao$^{*}$ \qquad Weiwei Wu$^{*}$ \qquad Gordon Wetzstein\\
Stanford University\\
{\tt\small \url{https://weiweiwu007.github.io/c2s/}}
}

\begin{document}
\newcommand{\teaserscale}{1.0}
\newcommand{\teaserleftwidth}{0.734}
\newcommand{\teaserrightfile}{Figures/robomme_right_panel_arxiv_lowres.pdf}
\newcommand{\teasergap}{1.5pt}    \newsavebox{\teaserleftbox}
\newlength{\teaserW}\newlength{\teaserL}\newlength{\teaserR}\newlength{\teaserH}
\makeatletter
\twocolumn[{\renewcommand\twocolumn[1][]{#1}\maketitle
  \begin{center}
    \vspace{-1.5em}
    \setlength{\teaserW}{\teaserscale\textwidth}\setlength{\teaserL}{\teaserleftwidth\teaserW}\setlength{\teaserR}{\dimexpr\teaserW-\teaserL-\teasergap\relax}\sbox{\teaserleftbox}{\includegraphics[width=\teaserL]{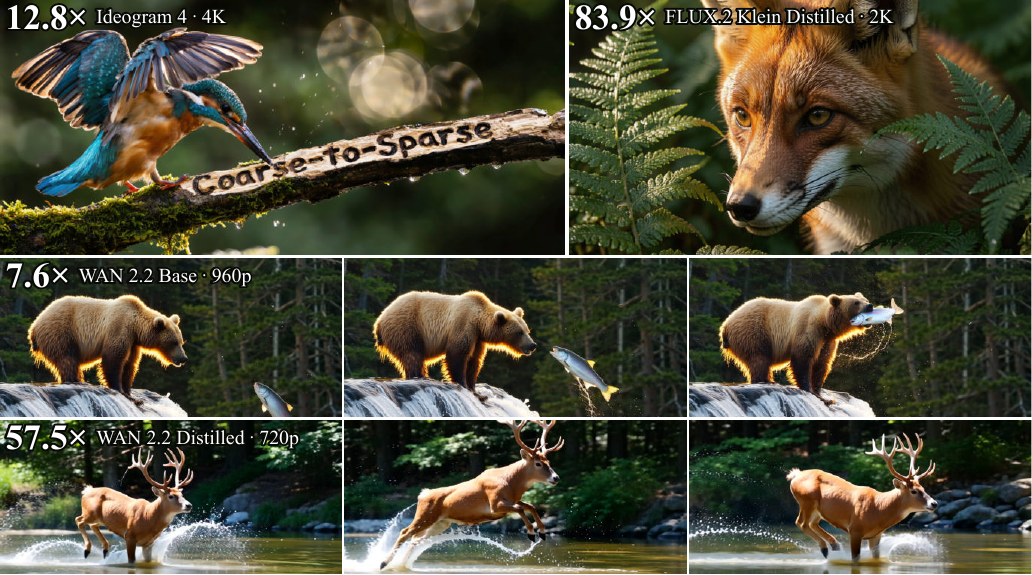}}\setlength{\teaserH}{\ht\teaserleftbox}\usebox{\teaserleftbox}\ifdim\teaserR>2pt
      \hspace{\teasergap}\if\relax\detokenize\expandafter{\teaserrightfile}\relax
        \setlength{\fboxsep}{0pt}\setlength{\fboxrule}{0.3pt}\fbox{\parbox[b][\dimexpr\teaserH-0.6pt\relax][c]{\dimexpr\teaserR-0.6pt\relax}{\centering\scriptsize\color{gray} RoboMME frames}}\else
        \includegraphics[width=\teaserR,height=\teaserH]{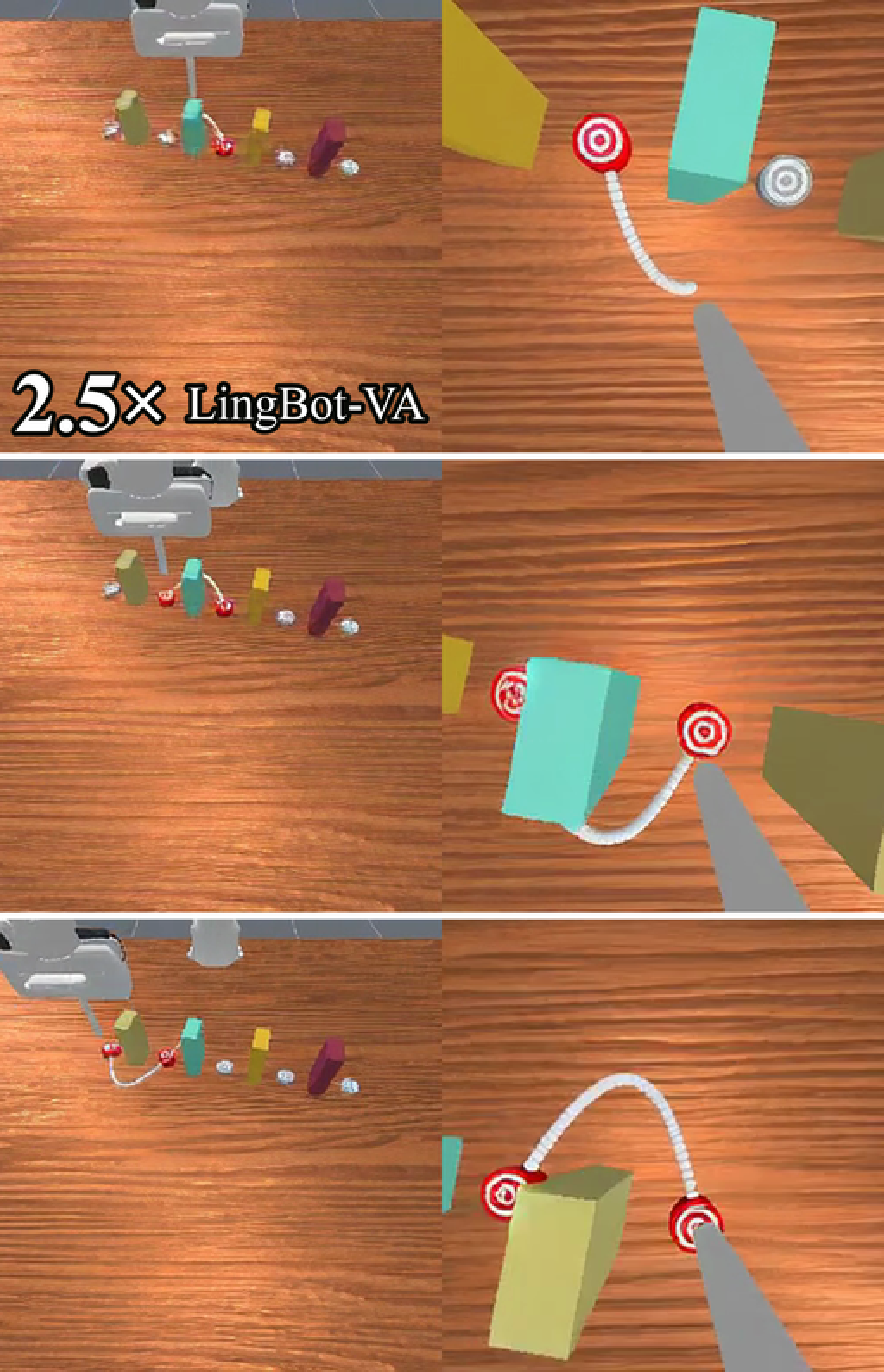}\fi
    \fi
    \def\@captype{figure}\caption{\textbf{Coarse-to-Sparse (C2S) Diffusion generations.} C2S significantly accelerates base and distilled image and video models training-free and without architectural modification, while maintaining high generation quality. C2S also enables post-training that further improves efficiency and quality, as well as compute-efficient pre-training, and accelerates world-action models while maintaining task success rate. The robot video frames (\textbf{right}) are generated by LingBot-VA~\cite{LiL-RSS-26} with C2S. Labels show the speedup over the base model.}
    \label{fig:teaser}
  \end{center}
}]
\makeatother

\def\endabstract{\par\vskip 12pt}

 {\let\thefootnote\relax\footnotetext{$^{*}$Equal contribution.}}

\begin{abstract}
Diffusion models have been widely used for visual content generation, but
self-attention in diffusion transformers scales quadratically with the number of
generated tokens, making it substantially more costly to scale to higher resolutions and longer videos.
The power-law spectra of images and videos suggest that diffusion models
resolve coarse low-frequency structure early in denoising, with attention
increasingly localized as high-frequency details emerge.
We propose Coarse-to-Sparse (C2S) Diffusion, a principled framework that accelerates diffusion models by
progressively increasing resolution and localizing attention during denoising.
To this end, we use the model's power spectrum to determine
spatiotemporal coarse and sparse schedules with only two hyperparameters.
C2S accelerates pre-trained diffusion models training-free by up to
$\textit{12.8}\times$ on images, $\textit{7.6}\times$ on videos, and $\textit{86.6}\times$ with
few-step distillation, generating faster than one base-model denoising step while
maintaining high generation quality.
It also accelerates world-action models while maintaining success rate, improves quality and efficiency with
post-training, and supports pre-training with an order of magnitude less compute.
\end{abstract}
 \section{Introduction}
\label{sec:intro}

Diffusion models have driven rapid progress in image and video
generation~\cite{ideogram-4-2026,flux3,wan2025,minimaxh3},
world modeling~\cite{ali2025world,lingbot-world}, and
robotics~\cite{flux3,zhang2026native,intelligence2604pi0}.
Modern diffusion models increasingly adopt the diffusion transformer
(DiT) architecture~\cite{peebles2023scalable} and the flow matching
formulation~\cite{lipman2023flow} to iteratively transform noise
into data~\cite{sohl2015deep,ho2020denoising}.
However, as the demand for high-resolution images, long videos, and more capable robotic policies continues to increase, DiTs become bottlenecked by self-attention, whose computational cost grows quadratically in token count.
A shift toward more efficient use of tokens and their interactions throughout the diffusion process therefore provides a general and architecture-compatible way to further scale these models.

\begin{figure}[t]
  \centering
  \includegraphics[width=\columnwidth]{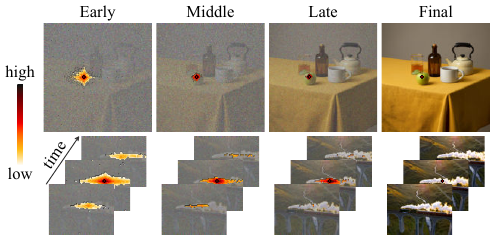}
  \caption{\textbf{Attention localization in diffusion models.} For the marked token \protect\raisebox{0.15ex}{\setlength{\unitlength}{1pt}\begin{picture}(4,4)\put(2,2){\color{black}\circle*{4}}\put(2,2){\color{red}\circle*{2.5}}\end{picture}}, we highlight the top 50\% of its attention mass, averaged over all heads and blocks, at early, middle, and late denoising stages, next to the final output. \textbf{Top:} image generation with FLUX 3 Image Klein Base~\cite{flux3}. \textbf{Bottom:} video generation with WAN 2.2 A14B~\cite{wan22a14b}. On average, attention becomes increasingly local in both space and time as denoising progresses.}
  \label{fig:denoising_stages}
  \vspace{-10pt} \end{figure}

The data that diffusion models learn to generate, typically natural images, videos, or their encoded latents~\cite{Rombach_2022_CVPR}, exhibit power-law frequency spectra, in which higher frequencies carry substantially less power than lower ones~\cite{ruderman1993statistics,xiao2026spectral}.
These statistics help explain spectral autoregression: on average, diffusion models generate coarse low-frequency structure before fine detail~\cite{rissanen2023generative,dieleman2024spectral}.
This motivates progressive resolution generation, which increases token resolution as details emerge.
The same power-law structure also explains a related but distinct phenomenon: \emph{attention localization} (Fig.~\ref{fig:denoising_stages}).
As low frequencies are resolved early in denoising, uncertainty concentrates in higher frequencies associated with local details, making attention increasingly localized around each token (Sec.~\ref{sec:attention_schedule}).
Together, these phenomena underlie the central insight of our work: using the model's power spectrum to jointly guide resolution and attention sparsity during denoising.

Existing progressive resolution methods gradually increase resolution during denoising, but often rely on specialized training architectures~\cite{gu2024matryoshka,jin2025pyramidal}, heuristic resolution schedules~\cite{zhang2025trainingfree,zheng2026sketch}, or additional learned modules~\cite{tang2025lssgen}.
While resolution schedules can also be derived directly from the model's power spectrum~\cite{xiao2026spectral}, progressive resolution alone still incurs the full computational cost once the target resolution is reached.
Attention localization thus offers a complementary opportunity to further reduce this computational cost by sparsifying self-attention, with increasing benefits later in denoising when the resolution is high.
In our context, coarse refers to reduced resolution and sparse refers to \emph{localized} attention, where each token attends only to a neighborhood around itself.

\begin{figure*}[t]
  \centering
  \includegraphics[width=\textwidth]{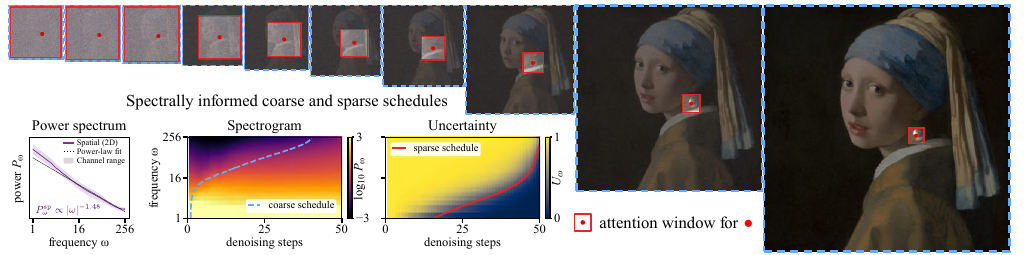}
  \caption{\textbf{Coarse-to-Sparse (C2S) Diffusion for image generation.} C2S progressively increases resolution from coarse to fine while localizing attention from dense to sparse along the denoising trajectory (\textbf{top}). Our spectrally informed coarse and sparse schedules, derived from the model's power spectrum (\textbf{bottom left}), follow the evolution of frequency power (\textbf{bottom middle}) and uncertainty (\textbf{bottom right}) throughout denoising. Early in denoising, weak high-frequency signal motivates coarse resolution, while later in denoising, uncertainty concentrates around higher frequencies, allowing attention to localize around finer details.}
  \label{fig:method}
  \vspace{-10pt} \end{figure*}

\begin{figure}[t]
  \centering
  \includegraphics[width=\columnwidth]{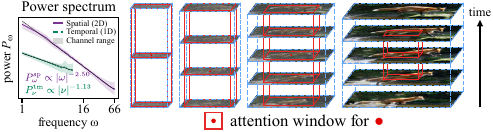}
  \caption{\textbf{Coarse-to-Sparse (C2S) Diffusion for video generation.} Videos exhibit distinct spatial and temporal spectral profiles, each characterized by a power law (\textbf{left}). These spectra inform anisotropic spatiotemporal coarse and sparse schedules, extending the image generation framework in Fig.~\ref{fig:method} to video (\textbf{right}).}
  \label{fig:video_pipeline}
  \vspace{-10pt} \end{figure}

In this paper, we propose \emph{Coarse-to-Sparse (C2S) Diffusion}, a principled framework that accelerates diffusion models by progressively increasing resolution and localizing attention during denoising.
From the model's power spectrum, we obtain spatiotemporal coarse and sparse schedules that set the resolution and the size of the attention window centered at each token at every denoising timestep (\cref{fig:method,fig:video_pipeline}).
The coarse schedule generalizes that of Xiao \etal~\cite{xiao2026spectral} to space and time, while the newly derived sparse schedule automatically adapts to the increasing resolution.
To our knowledge, C2S is the first framework to jointly guide spatiotemporal resolution and attention sparsity using the model's power spectrum.
This formulation requires only two hyperparameters, without additional heuristics or learned components, and is compatible with existing optimized attention kernels such as FlashAttention~\cite{dao2022flashattention}, turning attention sparsity directly into wall-clock speedups.

C2S accelerates state-of-the-art pre-trained diffusion models training-free and without architectural modification, achieving wall-clock speedups of up to $12.8\times$ for images and $7.6\times$ for videos.
Combined with orthogonal techniques such as distillation or feature caching, C2S reaches up to $86.6\times$ total acceleration and, with few-step distillation, generates faster than a single denoising step of the base model.
On world-action models for robotics, C2S runs $2.5\times$ faster with $32\%$ fewer memory tokens at a comparable success rate on long-horizon tasks.
C2S also improves quality and efficiency with post-training, and supports pre-training using an order of magnitude less compute, with compute-scaling behavior similar to standard pre-training.
To summarize:

\begin{itemize}

    \item We propose Coarse-to-Sparse (C2S) Diffusion, a principled framework that progressively increases resolution and localizes attention, supporting training-free inference, post-training, and compute-efficient pre-training.

    \item We derive a novel sparse schedule from the model's power spectrum and generalize the coarse schedule of Xiao \etal~\cite{xiao2026spectral}, jointly guiding spatiotemporal resolution and attention sparsity with only two hyperparameters.

    \item We demonstrate substantial wall-clock speedups on image, video, and world-action models while maintaining generation quality and task success, with further acceleration from distillation or feature caching.
\end{itemize}

 \section{Related Work}
\label{sec:formatting}

\vspace{-1pt}\paragraph{Spectral and spatial structure of diffusion models.}
Diffusion models for image and video generation, in pixel or latent space, exhibit spectral autoregression, on average generating low-frequency structure before high-frequency details~\cite{rissanen2023generative,dieleman2024spectral,falck2025fourier,starodubcev2026scale,xiao2026spectral}.
This spectral perspective has informed model design, training, and sampling~\cite{ning2025dctdiff,skorokhodov2025improving,esteves2026spectrallyguided,rajabi2026sega}.
Analyses of diffusion models also reveal that the denoiser depends on an increasingly local region of its input during denoising~\cite{kamb2025an,lukoianov2026locality,hunt2026exact}.
Motivated by both, C2S uses the model's power spectrum to jointly guide spatiotemporal resolution and attention sparsity throughout denoising.

\vspace{-4pt}\paragraph{Progressive resolution generation.}
Progressive resolution generation accelerates diffusion models by gradually increasing resolution during denoising.
Some approaches build this into the architecture or pre-training procedure~\cite{gu2024matryoshka,teng2024relay,jin2025pyramidal,ran2026tpdiff,Mukhopadhyay_2026_CVPR,pavasovic2026wait} and thus cannot be applied to existing pre-trained models, while training-free and post-training methods rely on heuristic resolution schedules~\cite{tian2025training,zhang2025trainingfree,jeong2026training,zheng2026sketch,sun2026just,zheng2026dynamic,wen2026selflift} or additional learned modules~\cite{tang2025lssgen,zheng2026multi}.
SPEED~\cite{xiao2026spectral} instead derives a resolution schedule from the model's power spectrum.
C2S generalizes this schedule to space and time and pairs it with a resolution-adaptive spatiotemporal sparse schedule, reducing computation even at full resolution.

 \vspace{-4pt}\paragraph{Efficient attention methods.}
Efficient attention methods reduce the quadratic cost of self-attention in diffusion transformers.
Linear attention replaces softmax attention with a linear-complexity operator~\cite{katharopoulos2020transformers,xie2024sana,liu2024linfusion}, but changes the architecture and thus requires training.
Sparse attention methods instead restrict which tokens attend to one another, but most require training to learn context selection, routing, or attention prediction~\cite{cai2026mixture,zhang2025faster,zhang2026sla2,han2026veda,liu2026clear}, and thus cannot be applied directly to pre-trained models.
Training-free approaches use hand-designed patterns~\cite{ren2025grouping,li2026radial,glorian2026lvsa,hassani2026generalized}, empirical profiling~\cite{yuan2024ditfastattn,zhang2025fast}, or content-adaptive pattern selection~\cite{yang2026sparse,zhang2025spargeattention,wu2026vmoba,zhang2025trainingfree,li2026pisa}.
Many also rely on specialized kernels~\cite{zhang2025fast,silveria2025chipmunk,yang2026sparse,zhang2025spargeattention}, whose overheads limit wall-clock gains.
In our work, sparse refers specifically to \emph{localized} attention within a window around each token.
In concurrent work, AReA~\cite{rajabi2026area} narrows attention from pooled global context to local windows using a hand-designed, content-adaptive schedule.
C2S instead localizes attention with a principled spatiotemporal sparse schedule derived from the model's power spectrum, couples it with progressive resolution, and supports existing optimized kernels.

\vspace{-4pt}\paragraph{Orthogonal acceleration approaches.}
Other approaches accelerate diffusion models by reducing sampling steps with fast solvers~\cite{song2021denoising,lu2022dpm,zhao2023unipc}, merging redundant tokens~\cite{bolya2023token,kim2024token,Wu_2025_ICCV,lu2025toma}, pruning or quantizing the network~\cite{fang2023structural,kim2024bk,fang2025tinyfusion,li2023qdiffusion,li2024svdquant,chen2025qdit}, distilling the model into a few-step student~\cite{salimans2022progressive,song2023consistency,yin2024one,gu2026anyflow,zhang2026simplifying}, or caching and forecasting features across denoising steps~\cite{liu2025timestep,liu2025reusing,feng2026hicache,ma2026magcache,chung2026seacache,han2026adaptive}.
C2S instead accelerates generation along an orthogonal axis, jointly scheduling spatiotemporal resolution and attention sparsity from the model's power spectrum, and combines with distillation and feature caching for further speedups.

\section{Preliminaries}
\label{sec:preliminaries}

\subsection{Diffusion Models and Flow Matching}
\label{sec:flow_matching}
Diffusion models~\cite{sohl2015deep,ho2020denoising} generate data by learning to reverse a noising process, transforming noise samples (\eg, Gaussian) into samples from the data distribution $p_{\mathrm{data}}$ in pixel or latent space~\cite{Rombach_2022_CVPR}.
Many modern models~\cite{flux3, wan2025, lingbot-world, zhang2026native} adopt flow matching~\cite{lipman2023flow}, which connects data $\mathbf{x}_0\sim p_{\mathrm{data}}$ and noise $\boldsymbol{\epsilon}\sim\mathcal{N}(0,I)$ through a linear path:
\begin{equation}
    \mathbf{x}_t=(1-t)\mathbf{x}_0+t\boldsymbol{\epsilon},
    \qquad t\in[0,1].
    \label{eq:flow_path}
\end{equation}
A network $\mathbf{v}_{\theta}(\mathbf{x}_t,t)$ learns to predict the velocity $\dot{\mathbf{x}}_t=\boldsymbol{\epsilon}-\mathbf{x}_0$ by minimizing the expected squared-error loss.
During inference, we draw $\mathbf{x}_1\sim\mathcal{N}(0,I)$ and integrate the ordinary differential equation $\mathrm{d}\mathbf{x}_t/\mathrm{d}t=\mathbf{v}_{\theta}(\mathbf{x}_t,t)$ from $t=1$ to $t=0$ to obtain a data sample $\mathbf{x}_0$.

\subsection{Diffusion Transformer Complexity}
\label{sec:transformer_complexity}
DiTs typically consist of a sequence of transformer blocks, each applying self-attention followed by multilayer perceptron (MLP) operations.
For $N$ tokens of dimension $D$ and an MLP expansion ratio of 4, each block requires
\begin{equation}
    \mathrm{FLOPs}_{\mathrm{block}}\approx \underbrace{4N^2D}_{\text{\ding{172} self-attention}}+\underbrace{24ND^2}_{\text{\ding{173} projections and MLP}},
    \label{eq:block_flops}
\end{equation}
counting each multiply--add as two floating-point operations (FLOPs) and keeping only matrix multiplications~\citep{chen2024edt}.
The first term dominates when $N>6D$, while the second term dominates when $N<6D$.
For example, $2048^2$ image generation with Ideogram~4 ($N=16384$, $D=4608$)~\cite{ideogram-4-2026} is dominated by the second term, while a 5-second, 16 FPS, 720p video with WAN~2.2 A14B ($N=75600$, $D=5120$)~\cite{wan22a14b} is dominated by the first term.

\begin{figure}[t]
  \centering
  \captionsetup{skip=1pt}
  \includegraphics[width=0.94\columnwidth]{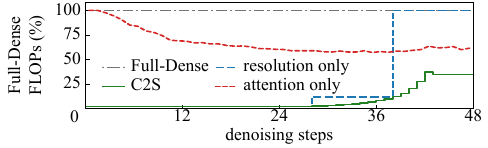}
  \caption{\textbf{Per-step FLOPs relative to full-resolution, dense-attention (Full-Dense) generation.} Resolution-only acceleration (SPEED~\cite{xiao2026spectral}) returns to full cost at the final resolution, and attention-only acceleration (DiTFastAttn~\cite{yuan2024ditfastattn}) retains the second term in Eq.~\eqref{eq:block_flops}, while C2S combines both benefits and reduces computation throughout denoising.}
  \label{fig:compute_analysis}
  \vspace{-10pt} \end{figure}
 
The two terms in Eq.~\eqref{eq:block_flops} reveal complementary opportunities for reducing computation along the denoising trajectory (Fig.~\ref{fig:compute_analysis}).
Progressive resolution methods reduce $N$ during early denoising, lowering both terms, but incur the full cost once the final resolution is reached.
Efficient attention methods reduce the first term but leave the second term unchanged.
Our Coarse-to-Sparse Diffusion framework combines these benefits, reducing token count early in denoising and localizing attention at higher resolutions, where a larger $N$ makes the first, quadratic term increasingly significant.

\subsection{Power Spectrum of Images and Videos}
\label{sec:image_statistics}
For an orthonormal spectral transform $\Phi$ (\eg, Fourier~\cite{fourier1822theorie} or discrete cosine~\cite{ahmed1974dct}) with a basis function $\phi_{\omega}$ for each frequency $\omega$, we write $x_0^{(\omega)}=\langle\mathbf{x}_0,\phi_{\omega}\rangle$ and call $P_{\omega}:=\mathbb{E}\bigl[|x_0^{(\omega)}|^2\bigr]$ the power spectrum of the data.
For natural images and videos, as well as their latents, $P_{\omega}$ follows a power law~\cite{ruderman1993statistics,xiao2026spectral}:
\begin{equation}
    P_{\omega}=A|\omega|^{-\beta},\quad A,\beta>0.
    \label{eq:power_law}
\end{equation}
Since the noise $\boldsymbol{\epsilon}$ in Eq.~\eqref{eq:flow_path} has unit expected power at every frequency, $P_{\omega}$ governs how each frequency evolves during denoising, which we use in Sec.~\ref{sec:method} to determine our spatiotemporal coarse and sparse schedules. \section{Coarse-to-Sparse Diffusion}
\label{sec:method}

Our Coarse-to-Sparse Diffusion framework leverages the spectral autoregression and attention localization properties of diffusion models, determining spatiotemporal coarse and sparse schedules from the model's power spectrum with only two hyperparameters, $\delta$ and $\eta$, to reduce computation throughout denoising for both images (Fig.~\ref{fig:method}) and videos (Fig.~\ref{fig:video_pipeline}).
We first present a spatiotemporal coarse schedule (Sec.~\ref{sec:progressive_resolution}), then introduce a sparse schedule that sets attention-window sizes while automatically adapting to changing resolutions (Sec.~\ref{sec:attention_schedule}), and finally extend both to post- and pre-training (Sec.~\ref{sec:coarse_to_sparse_training}).

\subsection{Spatiotemporal Coarse Resolution Schedule}
\label{sec:progressive_resolution}

\vspace{-1pt}\paragraph{Spatiotemporal frequency activation times.}
Spatial and temporal power spectra both follow a power law but with substantially different profiles (Fig.~\ref{fig:video_pipeline}, left), so we analyze the two domains separately.
In either domain, under $\Phi$, Eq.~\eqref{eq:flow_path} becomes
\begin{equation}
    x_t^{(\omega)}=(1-t)x_0^{(\omega)}+t\epsilon^{(\omega)},
    \qquad \epsilon^{(\omega)}\sim\mathcal{N}(0,1).
    \label{eq:spectral_flow_path}
\end{equation}
Assuming $x_0^{(\omega)}\sim\mathcal{N}(0,P_\omega)$, Xiao \etal~\cite{xiao2026spectral} define the $\delta$-optimal activation time of frequency $\omega$ as
\begin{equation}
    t_\omega=\left(1+\sqrt{\frac{\delta}{P_\omega(1+P_\omega-\delta)}}\right)^{-1},
    \qquad \delta\in(0,1).
    \label{eq:frequency_activation_time}
\end{equation}
For $t\geq t_\omega$, frequency $\omega$ is noise-dominated as its Bayes-optimal velocity is within mean-squared error $\delta$ of the noise $\epsilon^{(\omega)}$.
Applying Eq.~\eqref{eq:frequency_activation_time} to the spatial and temporal power spectra $P_\omega^{\mathrm{sp}}$ and $P_\nu^{\mathrm{tm}}$ yields activation times $t_\omega^{\mathrm{sp}}$ and $t_\nu^{\mathrm{tm}}$.

\vspace{-4pt}\paragraph{Timestep-dependent spatiotemporal resolutions.}
At each timestep $t$, we define the spatial and temporal frequency cutoffs as the highest frequencies whose $\delta$-optimal activation times have been reached:
\begin{equation}
    \omega_{\max}(t)=\max_{\omega:\,t\leq t_\omega^{\mathrm{sp}}}|\omega|,
    \quad
    \nu_{\max}(t)=\max_{\nu:\,t\leq t_\nu^{\mathrm{tm}}}|\nu|.
\label{eq:active_frequency_cutoffs}
\end{equation}
Let $\mathcal{S}_{\mathrm{sp}},\mathcal{S}_{\mathrm{tm}}\subset(0,1]$ denote the supported spatial and temporal resolution scales, where 1 denotes full resolution.
For a target resolution $T\times H\times W$ ($T=1$ for images), the Nyquist limits~\cite{nyquist1928certain} at scale $s$ are $\omega_{\mathrm{Nyq}}(s)=s\cdot\min(H,W)/2$ and $\nu_{\mathrm{Nyq}}(s)=s\cdot T/2$.
At each $t$, our coarse schedule gives the smallest supported scale whose Nyquist limit lies strictly above the corresponding frequency cutoff:
\begin{equation}
\medmuskip=2mu\thickmuskip=3mu\begin{aligned}
    s_{\mathrm{sp}}^*(t)&=\min\bigl(\{s\in\mathcal{S}_{\mathrm{sp}}:
    \omega_{\max}(t)<\omega_{\mathrm{Nyq}}(s)\}\cup\{1\}\bigr),\\
    s_{\mathrm{tm}}^*(t)&=\min\bigl(\{s\in\mathcal{S}_{\mathrm{tm}}:
    \nu_{\max}(t)<\nu_{\mathrm{Nyq}}(s)\}\cup\{1\}\bigr).
\end{aligned}
\label{eq:anisotropic_resolution_schedule}
\end{equation}
The spatial and temporal schedules are thus anisotropic while sharing a single error tolerance $\delta$.
With the temporal scale fixed at 1 and the spatial scales restricted to $S$ predefined resolution stages $0<s_1<\cdots<s_S=1$, Eq.~\eqref{eq:anisotropic_resolution_schedule} recovers the resolution transition times of Xiao \etal~\cite{xiao2026spectral} as a special case (see the supplementary material).
For resolution transitions, we use the same spectral noise expansion and timestep alignment mechanisms as~\cite{xiao2026spectral}.

\subsection{Spatiotemporal Sparse Attention Schedule}
\label{sec:attention_schedule}

\vspace{-1pt}\paragraph{Per-frequency Wiener filter.}
Under the Gaussian assumption $x_0^{(\omega)}\sim\mathcal{N}(0,P_\omega)$ of Sec.~\ref{sec:progressive_resolution}, the Bayes-optimal estimate of $x_0^{(\omega)}$ under expected squared error at each timestep $t$ is given by a Wiener filter~\cite{wiener1949extrapolation,lukoianov2026locality}:
\begin{equation}
    \mathbb{E}\!\left[x_0^{(\omega)}\mid\mathbf{x}_t,t\right]
    =\underbrace{\frac{P_\omega}{P_\omega+\sigma_t^2}}_{H_\omega(t)}
    \frac{x_t^{(\omega)}}{1-t},
    \qquad t\in(0,1),
    \label{eq:c2s_posterior_mean}
\end{equation}
where $H_\omega(t)$ is the Wiener gain and $\sigma_t=t/(1-t)$ is the effective noise level at timestep $t$~\cite{kingma2021variational}.

{
\vspace{-4pt}\paragraph{Timestep-dependent $\eta$-resolved frequency.}
We quantify the remaining uncertainty of frequency $\omega$ at timestep $t$, $U_\omega(t)$, by its posterior variance normalized by its prior variance:
\begin{equation}
    U_\omega(t):=\frac{\operatorname{Var}\!\left[x_0^{(\omega)}\mid\mathbf{x}_t,t\right]}{P_\omega}.
    \label{eq:c2s_uncertainty_definition}
\end{equation}
Given an uncertainty threshold $\eta\in(0,1)$, we define frequency $\omega$ to be \emph{$\eta$-resolved} at timestep $t$ if $U_\omega(t)\leq\eta$.

}

{
\begin{proposition}[Highest $\eta$-resolved frequency]
\label{prop:c2s_resolved_frequency}
Under the power law in Eq.~\eqref{eq:power_law}, the highest $\eta$-resolved frequency at timestep $t$, $\omega_{\eta}(t):=\max\bigl\{|\omega|:U_\omega(t)\leq\eta\bigr\}$, is
\begin{equation}
    \omega_{\eta}(t)=\left[\frac{A\eta}{\sigma_t^2(1-\eta)}\right]^{1/\beta}.
    \label{eq:c2s_resolved_frequency_cutoff}
\end{equation}
\end{proposition}

Intuitively, the proposition shows that the highest $\eta$-resolved frequency increases as noise decreases, so lower frequencies are resolved before higher ones during denoising.
By the convolution theorem, the per-frequency Wiener filter in Eq.~\eqref{eq:c2s_posterior_mean} is equivalent to convolution with a spatiotemporal kernel, whose extent we relate to $\omega_{\eta}(t)$ below.

\begin{table*}[t]
  \centering
  \caption{\textbf{Training-free image generation with Ideogram~4~\cite{ideogram-4-2026} and FLUX~3 Image Klein Base~\cite{flux3}.}
    On 500 Aesthetic-Eval~\cite{zhang2025ultra} prompts at $4096^2$, all baselines and ablations are time-matched to C2S by step reduction.
    We report wall-clock denoising speedup (Spd.), HPSv3 (HP3), HPSv2.1 (HP2.1), ImageReward (IR), PickScore (PS), CLIP-IQA$+$ (CQA+), MUSIQ (MSQ), VQAScore (VQA), and CLIP, with the \bestmark{best} and \secondmark{second-best} accelerated results highlighted.
    C2S outperforms \resmark{resolution-only} and \attnmark{attention-only} baselines on both models.}
  \label{tab:latent_image_main}
  \setlength{\tabcolsep}{3pt}
  \setlength{\aboverulesep}{0pt}
  \setlength{\belowrulesep}{0pt}
  \renewcommand{\arraystretch}{1.05} \resizebox{\textwidth}{!}{\begin{tabular}{c l ccccccccc c|c ccccccccc}
    \toprule
    && \multicolumn{9}{c}{Ideogram 4} &&& \multicolumn{9}{c}{FLUX~3} \\
    \cmidrule(lr){3-11} \cmidrule(lr){14-22}
    & Method & Spd.$\uparrow$ & HP3$\uparrow$ & HP2.1$\uparrow$ & IR$\uparrow$ & PS$\uparrow$ & CQA+$\uparrow$ & MSQ$\uparrow$ & VQA$\uparrow$ & CLIP$\uparrow$
      &&& Spd.$\uparrow$ & HP3$\uparrow$ & HP2.1$\uparrow$ & IR$\uparrow$ & PS$\uparrow$ & CQA+$\uparrow$ & MSQ$\uparrow$ & VQA$\uparrow$ & CLIP$\uparrow$ \\
    \midrule
    \rowcolor{refgray}
    & Full-Dense
      & 1.0$\times$ & 11.04 & 0.279 & 0.969 & 22.96 & 0.546 & 42.85 & 0.948 & 33.32
      &&& 1.0$\times$ & 11.51 & 0.305 & 1.364 & 23.02 & 0.579 & 42.57 & 0.959 & 34.68 \\
    \hdashline\noalign{\vskip 2pt}
    \cellcolor{resgroup} & RALU~\cite{jeong2026training}
      & 11.5$\times$ & $-$4.45 & 0.144 & $-$1.313 & 19.43 & 0.453 & 24.67 & 0.679 & 27.40
      &&& 7.5$\times$ & 9.47 & 0.286 & 1.295 & 22.55 & 0.512 & 38.56 & \second{0.958} & 34.53 \\
    \cellcolor{resgroup} & JiT~\cite{sun2026just}
      & 11.9$\times$ & 8.96 & 0.253 & 0.674 & 22.22 & 0.513 & 41.04 & 0.943 & 32.76
      &&& \second{8.0$\times$} & 9.13 & 0.281 & 1.175 & 22.32 & 0.523 & 37.52 & 0.954 & 34.49 \\
    \cellcolor{resgroup} & SPEED~\cite{xiao2026spectral}
      & 10.4$\times$ & 10.74 & 0.278 & 0.942 & 22.61 & 0.580 & 44.08 & \best{0.947} & 32.29
      &&& 7.7$\times$ & 10.73 & 0.299 & 1.347 & 22.80 & 0.613 & 41.78 & \best{0.959} & 34.71 \\
    \cellcolor{resgroup} & C2S (no attention)
      & \second{12.7$\times$} & \second{10.88} & \second{0.283} & \second{0.951} & \second{22.74} & 0.576 & 44.43 & \best{0.947} & 32.37
      &&& 7.6$\times$ & \second{11.17} & \second{0.304} & \second{1.376} & \second{22.81} & \second{0.642} & \second{41.98} & \best{0.959} & \second{34.72} \\
    \cellcolor{attngroup} & DiTFastAttn~\cite{yuan2024ditfastattn}
      & 9.8$\times$ & 1.54 & 0.192 & $-$0.241 & 20.88 & 0.442 & 25.06 & 0.865 & 30.92
      &&& 7.0$\times$ & 8.53 & 0.273 & 1.158 & 22.35 & 0.478 & 33.64 & 0.956 & 34.30 \\
    \cellcolor{attngroup} & AReA~\cite{rajabi2026area}
      & 11.6$\times$ & 10.18 & 0.274 & 0.894 & 22.67 & 0.550 & 43.54 & \second{0.945} & \second{32.82}
      &&& 7.9$\times$ & 9.50 & 0.280 & 1.226 & 22.61 & 0.553 & 37.79 & \second{0.958} & 34.47 \\
    \cellcolor{attngroup} & C2S (no resolution)
      & 12.1$\times$ & 6.46 & 0.234 & 0.436 & 21.76 & 0.444 & 31.70 & 0.915 & 32.20
      &&& 7.2$\times$ & 9.99 & 0.289 & 1.279 & 22.74 & 0.509 & 37.38 & \second{0.958} & 34.44 \\
    \cellcolor{attngroup} & C2S (no schedule)
      & \second{12.7$\times$} & 6.59 & 0.217 & $-$0.749 & 20.35 & \second{0.583} & \second{44.78} & 0.877 & 29.04
      &&& 7.9$\times$ & 8.05 & 0.261 & 0.240 & 21.28 & 0.560 & 37.15 & 0.910 & 32.32 \\
     \cellcolor{jointgroup} & \textbf{C2S}
      & \best{12.8$\times$} & \best{11.08} & \best{0.286} & \best{0.960} & \best{22.76} & \best{0.602} & \best{45.68} & \best{0.947} & \best{32.92}
      &&& \best{8.2$\times$} & \best{11.55} & \best{0.307} & \best{1.394} & \best{22.98} & \best{0.654} & \best{42.21} & \best{0.959} & \best{34.80} \\
    \bottomrule
  \end{tabular}}
  \vspace{-8pt} \end{table*}

\begin{figure*}[t]
  \centering
  \includegraphics[width=\textwidth]{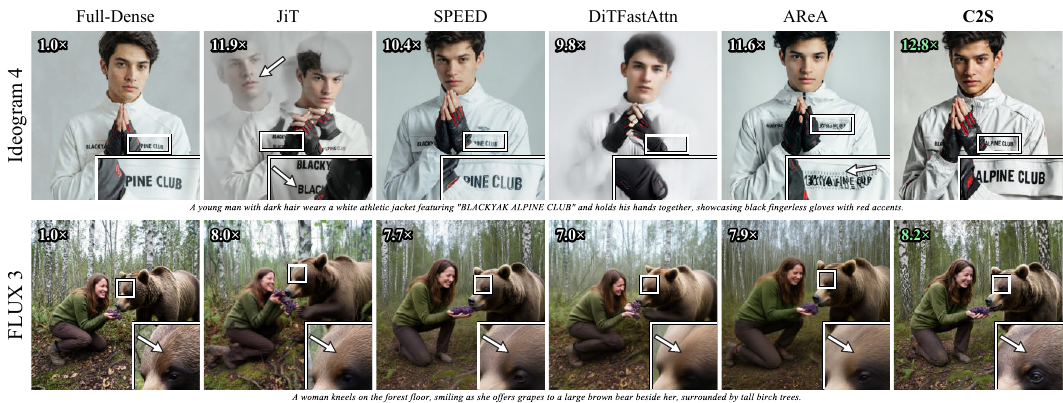}
  \caption{\textbf{Qualitative comparisons on Ideogram~4~\cite{ideogram-4-2026} (top) and FLUX~3~\cite{flux3} (bottom).} The corresponding image prompts are included underneath each row. Compared with other acceleration baselines at similar wall-clock speedups, C2S generates images with better text rendering quality, stronger color contrast, and sharper details.}
  \label{fig:qual_v2}
  \vspace{-10pt} \end{figure*}
 }

{
\begin{corollary}[Wiener kernel extent]
\label{cor:attention_localization}
The wavelength of the highest $\eta$-resolved frequency at timestep $t$ is proportional to the Wiener kernel's extent:
\begin{equation}
    \frac{1}{\omega_\eta(t)}
    =\left(\frac{1-\eta}{\eta}\right)^{1/\beta}L(t),
    \label{eq:c2s_boundary_wavelength}
\end{equation}
where $L(t)=(\sigma_t^2/A)^{1/\beta}$ sets the kernel's extent, the distance over which it assigns substantial weight to nearby inputs~\cite{hunt2026exact}.
\end{corollary}

Detailed proofs of the proposition and the corollary are in the supplementary.
Together, they show that the Wiener kernel shrinks as noise decreases, in proportion to the wavelength of the highest $\eta$-resolved frequency, which analytically motivates attention localization in diffusion models.

\vspace{-4pt}\paragraph{Spatiotemporal sparse schedule.}
Guided by the corollary, our closed-form sparse schedule sets the size $a(t)$ of the attention window centered at each token to one period of the highest $\eta$-resolved frequency at timestep $t$, measured in tokens at the current resolution $G(t)$:
\begin{equation}
    a(t)=\frac{G(t)}{\omega_\eta(t)}.
    \label{eq:c2s_attention_window}
\end{equation}
The window size $a(t)$ thus tracks the Wiener kernel's extent, with $\eta$ controlling the proportionality factor.
Applying Eq.~\eqref{eq:c2s_attention_window} separately to the spatial and temporal spectra gives anisotropic sparse schedules $a^{\mathrm{sp}}(t)$ and $a^{\mathrm{tm}}(t)$ under a shared uncertainty threshold $\eta$, which automatically adapt to the changing resolution from Sec.~\ref{sec:progressive_resolution} through $G(t)$.

}

\subsection{Training with Coarse-to-Sparse Diffusion}
\label{sec:coarse_to_sparse_training}

C2S supports both post-training of pre-trained diffusion models and compute-efficient pre-training from scratch.
At each sampled timestep $t$, training uses the same spatiotemporal coarse and sparse schedules as inference, with input resolution given by $s_{\mathrm{sp}}^*(t)$, $s_{\mathrm{tm}}^*(t)$ and attention-window sizes set to $a^{\mathrm{sp}}(t)$, $a^{\mathrm{tm}}(t)$.
As stage-wise velocity targets~\cite{xiao2026spectral} require a predefined set of resolution stages, we instead define the training target per frequency, which removes this requirement.
In the notation of Eq.~\eqref{eq:spectral_flow_path}, the training input and velocity target for each frequency $\omega$ below the Nyquist limit of this resolution are
\begin{equation}
    \begin{aligned}
    x_t^{(\omega)}&=\Bigl(1-\frac{t}{\tau_\omega}\Bigr)x_0^{(\omega)}+t\,\epsilon^{(\omega)},\\
    v^{(\omega)}&=\epsilon^{(\omega)}-\frac{x_0^{(\omega)}}{\tau_\omega},
    \end{aligned}
    \label{eq:c2s_frequency_target}
\end{equation}
where $\tau_\omega\geq t$ is the timestep at which the Nyquist limit under the coarse schedule first exceeds $\omega$ during denoising.
Intuitively, each frequency follows its own linear path from noise at $\tau_\omega$ to data at $t=0$.
For videos, a spatiotemporal frequency $(\omega,\nu)$ uses $\tau_{\omega,\nu}=\min(\tau_\omega^{\mathrm{sp}},\tau_\nu^{\mathrm{tm}})$, the timestep at which both the spatial and temporal Nyquist limits exceed $\omega$ and $\nu$, respectively.
Applying $\Phi^{-1}$ to these coefficients gives $\mathbf{x}_t$ and the velocity target $\mathbf{v}$, on which we minimize the squared-error velocity prediction loss.
For pre-training, we compute the power spectrum from the encoded training latents. In both settings, $\delta$ and $\eta$ are chosen before training.
 \section{Experiments}
\label{sec:experiments}

\subsection{Setup}
\label{sec:setup}

\vspace{-1pt}\paragraph{Models, benchmarks, and metrics.}
We evaluate C2S on image generation with Ideogram~4~\cite{ideogram-4-2026} and FLUX~3 Image Klein Base~\cite{flux3} across human preference (HPSv3~\cite{ma2025hpsv3}, HPSv2.1~\cite{wu2023human}, ImageReward~\cite{xu2023imagereward}, PickScore~\cite{kirstain2023pickapic}), image quality (CLIP-IQA$+$~\cite{wang2023exploring}, MUSIQ~\cite{ke2021musiq}), and prompt alignment (VQAScore~\cite{lin2024evaluating}, CLIP score~\cite{hessel2021clipscore}).
We also evaluate C2S on video generation with WAN~2.2 T2V A14B~\cite{wan22a14b} using VBench~\cite{huang2024vbench} quality metrics, and on world-action models with LingBot-VA~\cite{LiL-RSS-26} using RoboMME~\cite{dai2026robomme}, a benchmark for long-horizon manipulation tasks that require memory.
To fully demonstrate the capability of C2S in diffusion acceleration, we use $4096^2$ resolution for image generation and 720p and 960p for video generation, where both the first and second terms in Eq.~\eqref{eq:block_flops} are significant.
We use each model's default inference settings and report wall-clock denoising speedups timed on one NVIDIA B200 GPU.

\begin{table*}[t]
  \centering
  \caption{\textbf{Training-free video generation with WAN~2.2 A14B~\cite{wan22a14b} at 720p and 960p.}
    On 200 prompts with 5-second, 16 FPS videos, all baselines and ablations are time-matched to C2S by step reduction.
    We report wall-clock denoising speedup (Spd.), VBench quality score (Qual.)~\cite{huang2024vbench}, aesthetic quality (AQ), imaging quality (IQ), subject consistency (SC), background consistency (BC), temporal flickering (FL), motion smoothness (MS), and dynamic degree (DD), with the \bestmark{best} and \secondmark{second-best} accelerated results highlighted.
    At both resolutions, C2S outperforms \resmark{resolution-only} and \attnmark{attention-only} baselines and Jenga, a \jointmark{joint} method with heuristic schedules and a customized kernel.}
  \label{tab:latent_video_main}
  \setlength{\tabcolsep}{3pt}
  \setlength{\aboverulesep}{0pt}
  \setlength{\belowrulesep}{0pt}
  \renewcommand{\arraystretch}{1.05} \resizebox{\textwidth}{!}{\begin{tabular}{c l ccccccccc c|c ccccccccc}
    \toprule
    && \multicolumn{9}{c}{720p ($81{\times}720{\times}1280$)} &&& \multicolumn{9}{c}{960p ($81{\times}960{\times}1664$)} \\
    \cmidrule(lr){3-11} \cmidrule(lr){14-22}
    & Method & Spd.$\uparrow$ & Qual.$\uparrow$ & AQ$\uparrow$ & IQ$\uparrow$ & SC$\uparrow$ & BC$\uparrow$ & FL$\uparrow$ & MS$\uparrow$ & DD$\uparrow$
      &&& Spd.$\uparrow$ & Qual.$\uparrow$ & AQ$\uparrow$ & IQ$\uparrow$ & SC$\uparrow$ & BC$\uparrow$ & FL$\uparrow$ & MS$\uparrow$ & DD$\uparrow$ \\
    \midrule
    \rowcolor{refgray}
    & Full-Dense
      & 1.0$\times$ & 0.8269 & 0.6258 & 0.6939 & 0.9384 & 0.9534 & 0.9660 & 0.9828 & 0.6650
      &&& 1.0$\times$ & 0.8237 & 0.6376 & 0.6896 & 0.9401 & 0.9534 & 0.9677 & 0.9836 & 0.5900 \\
    \hdashline\noalign{\vskip 2pt}
    \cellcolor{resgroup} & SPEED~\cite{xiao2026spectral}
      & \second{3.8$\times$} & 0.8196 & 0.6219 & 0.6714 & 0.9341 & 0.9534 & 0.9669 & 0.9810 & 0.6400
      &&& 6.7$\times$ & 0.8140 & 0.6411 & 0.6498 & 0.9324 & 0.9504 & 0.9661 & 0.9794 & 0.6000 \\
    \cellcolor{resgroup} & C2S (no attention)
      & \best{3.9$\times$} & \second{0.8227} & \second{0.6243} & 0.6743 & \second{0.9356} & \second{0.9546} & \best{0.9725} & 0.9808 & 0.6350
      &&& \best{7.6$\times$} & \second{0.8210} & \second{0.6434} & 0.6579 & \second{0.9331} & 0.9515 & \best{0.9715} & \second{0.9826} & 0.6150 \\
    \cellcolor{attngroup} & SVG2~\cite{yang2026sparse}
      & \second{3.8$\times$} & 0.8164 & 0.6200 & 0.6541 & 0.9322 & 0.9501 & 0.9667 & 0.9806 & 0.6550
      &&& 6.9$\times$ & 0.8053 & 0.6127 & 0.5978 & 0.9273 & 0.9494 & \second{0.9708} & 0.9811 & 0.6250 \\
    \cellcolor{attngroup} & RadialAttention~\cite{li2026radial}
      & \best{3.9$\times$} & 0.8168 & 0.6192 & 0.6596 & 0.9311 & 0.9485 & 0.9662 & 0.9806 & 0.6600
      &&& 6.9$\times$ & 0.8091 & 0.6173 & 0.6183 & 0.9261 & 0.9498 & 0.9683 & 0.9804 & 0.6450 \\
    \cellcolor{attngroup} & C2S (no resolution)
      & \best{3.9$\times$} & 0.8177 & 0.6195 & 0.6665 & 0.9283 & 0.9470 & 0.9653 & 0.9803 & \second{0.6750}
      &&& 6.8$\times$ & 0.8110 & 0.6188 & 0.6298 & 0.9301 & 0.9514 & 0.9692 & 0.9811 & 0.6200 \\
    \cellcolor{attngroup} & C2S (no schedule)
      & \second{3.8$\times$} & 0.8089 & 0.6205 & \second{0.6774} & 0.8844 & 0.9255 & 0.9669 & \second{0.9823} & \second{0.6750}
      &&& 7.1$\times$ & 0.8063 & 0.6264 & \second{0.6689} & 0.8843 & 0.9247 & 0.9672 & 0.9820 & \second{0.6500} \\
    \cellcolor{jointgroup} & Jenga~\cite{zhang2025trainingfree}
      & \best{3.9$\times$} & 0.8193 & 0.6232 & 0.6653 & 0.9271 & 0.9544 & 0.9646 & 0.9798 & \best{0.6800}
      &&& \second{7.3$\times$} & 0.8120 & 0.6433 & 0.6327 & 0.9225 & \best{0.9527} & 0.9627 & 0.9770 & \best{0.6550} \\
    \cellcolor{jointgroup} & \textbf{C2S}
      & \best{3.9$\times$} & \best{0.8285} & \best{0.6300} & \best{0.6865} & \best{0.9363} & \best{0.9552} & \second{0.9709} & \best{0.9844} & 0.6550
      &&& \best{7.6$\times$} & \best{0.8288} & \best{0.6508} & \best{0.6884} & \best{0.9347} & \second{0.9519} & 0.9705 & \best{0.9835} & 0.6350 \\
    \bottomrule
  \end{tabular}}
  \vspace{-8pt} \end{table*}

 \begin{table*}[t]
  \centering
  \caption{\textbf{Compatibility of C2S with distillation on FLUX~3 Image Klein~\cite{flux3} and WAN~2.2 A14B~\cite{wan22a14b}.}
    C2S uses the same checkpoint, step count, and denoising schedule as each distilled model, which for WAN~2.2 is the WAN2.2-Lightning V2.0 model~\cite{wan22lightning}.
    Effective steps (Eff. steps) equal the base step count (50 for images, 40 for videos) divided by the speedup (Spd.).
    Metrics and highlighting follow Tables~\ref{tab:latent_image_main} and~\ref{tab:latent_video_main}.
    On both models, C2S generates high-quality results in less time than a single base-model denoising step.}
  \label{tab:compatibility_distillation}
  \setlength{\tabcolsep}{3pt}
  \setlength{\aboverulesep}{0pt}
  \setlength{\belowrulesep}{0pt}
  \renewcommand{\arraystretch}{1.05} \resizebox{\textwidth}{!}{\begin{tabular}{l cccccccccc c|c cccccccccc}
    \toprule
    & \multicolumn{10}{c}{FLUX~3 Image Klein ($4096{\times}4096$)} &&& \multicolumn{10}{c}{WAN 2.2 A14B (720p)} \\
    \cmidrule(lr){2-11} \cmidrule(lr){14-23}
    Method & Spd.$\uparrow$ & Eff. steps$\downarrow$ & HP3$\uparrow$ & HP2.1$\uparrow$ & IR$\uparrow$ & PS$\uparrow$ & CQA+$\uparrow$ & MSQ$\uparrow$ & VQA$\uparrow$ & CLIP$\uparrow$
      &&& Spd.$\uparrow$ & Eff. steps$\downarrow$ & Qual.$\uparrow$ & AQ$\uparrow$ & IQ$\uparrow$ & SC$\uparrow$ & BC$\uparrow$ & FL$\uparrow$ & MS$\uparrow$ & DD$\uparrow$ \\
    \midrule
    \rowcolor{refgray}
    Base
      & 1.0$\times$ & 50.00 & 11.51 & 0.305 & 1.364 & 23.02 & 0.579 & 42.57 & 0.959 & 34.68
      &&& 1.0$\times$ & 40.00 & 0.8269 & 0.6258 & 0.6939 & 0.9384 & 0.9534 & 0.9660 & 0.9828 & 0.6650 \\
    \hdashline\noalign{\vskip 2pt}
    Distilled
      & \second{5.8$\times$} & \second{8.62} & \best{12.11} & \best{0.310} & \second{1.390} & \best{23.29} & \second{0.553} & \best{41.54} & \best{0.957} & \second{34.20}
      &&& \second{19.9$\times$} & \second{2.01} & \second{0.8156} & \second{0.6389} & \best{0.7127} & \second{0.9330} & \second{0.9481} & \second{0.9278} & \second{0.9679} & \best{0.7900} \\
    + \textbf{C2S}
      & \best{86.6$\times$} & \best{0.58} & \second{11.91} & \second{0.309} & \best{1.398} & \second{23.15} & \best{0.648} & \second{40.84} & \second{0.956} & \best{34.35}
      &&& \best{57.5$\times$} & \best{0.70} & \best{0.8362} & \best{0.6453} & \second{0.7054} & \best{0.9458} & \best{0.9547} & \best{0.9549} & \best{0.9811} & \second{0.7750} \\
    \bottomrule
  \end{tabular}}
  \vspace{-8pt} \end{table*}

 \vspace{-4pt}\paragraph{Experimental details.}
We use full-resolution, dense-attention inference (Full-Dense) of each model as the reference, and compare C2S against diffusion acceleration methods that are resolution-only (RALU~\cite{jeong2026training}, JiT~\cite{sun2026just}, SPEED~\cite{xiao2026spectral}), attention-only (DiTFastAttn~\cite{yuan2024ditfastattn} and AReA~\cite{rajabi2026area} for images, SVG2~\cite{yang2026sparse} and RadialAttention~\cite{li2026radial} for videos), or joint (Jenga~\cite{zhang2025trainingfree}, with heuristic schedules and a customized kernel implementation).
We also include three ablations: C2S (no attention), which applies spatiotemporal progressive resolution only, C2S (no resolution), which only localizes attention with our spatiotemporal sparse schedule, and C2S (no schedule), which further replaces that schedule with a fixed attention window.
We reduce the denoising steps of each baseline and ablation to match the runtime of C2S at the model's default step count.
Post-trained models use the same inference settings as their pre-trained backbones.
The $(\delta,\eta)$ values, implementation details, and extended ablations and results, including $2048^2$ image generation, are in the supplementary.

\subsection{Training-Free Generation}
\label{sec:training_free}

\vspace{-1pt}\paragraph{Image generation.}
C2S accelerates denoising by $12.8\times$ on Ideogram~4 and $8.2\times$ on FLUX~3 (Table~\ref{tab:latent_image_main}), with no denoising step using both full resolution and dense attention, while matching Full-Dense quality and outperforming other acceleration baselines at matched runtime.
C2S even scores slightly above Full-Dense on several human preference ($+0.04$ HPSv3 on both models) and image quality metrics ($+0.075$ CLIP-IQA$+$ on FLUX~3, $+2.83$ MUSIQ on Ideogram~4), consistent with its accurate text rendering, strong color contrast, and sharp details in Figs.~\ref{fig:teaser} and~\ref{fig:qual_v2}.
We hypothesize that early denoising at lower resolutions, which are better represented in pre-training, helps establish global composition, while local attention later in denoising benefits sharp details.
In the supplementary, we further show that C2S generates $4096^2$ images up to $1.4\times$ faster than Full-Dense generates $2048^2$ images, despite $4\times$ more tokens and $16\times$ the self-attention cost (Eq.~\eqref{eq:block_flops}).

\vspace{-4pt}\paragraph{Video generation.}
For videos, the spatiotemporal schedules of C2S provide further acceleration along the temporal axis.
As shown in Table~\ref{tab:latent_video_main}, C2S achieves wall-clock denoising speedups of $3.9\times$ with WAN~2.2 A14B at 720p and $7.6\times$ at 960p, while preserving the generation quality of Full-Dense (Fig.~\ref{fig:teaser}) and reaching the highest VBench quality score ($0.8285$ and $0.8288$), aesthetics, and subject consistency among acceleration methods in both settings.

\vspace{-4pt}\paragraph{Compatibility with other acceleration methods.}
C2S is compatible with orthogonal acceleration methods such as distillation and feature caching without additional training.
Applied to the distilled FLUX~3 Image Klein~\cite{flux3} and WAN~2.2 A14B~\cite{wan22lightning} models, C2S achieves $86.6\times$ and $57.5\times$ total denoising speedups over the undistilled base models, up to $14.9\times$ over distillation alone, while maintaining high generation quality (Table~\ref{tab:compatibility_distillation}).
These speedups correspond to effectively only $0.58$ image and $0.70$ video base-model steps, enabling generation faster than a single denoising step of the base model, a result very challenging to achieve through few-step distillation alone.
In the supplementary, we show $83.9\times$ total speedup on FLUX.2 Klein distilled~\cite{flux2klein} (Fig.~\ref{fig:teaser}) and up to $27.7\times$ when applying C2S on top of feature caching while preserving high quality.

\subsection{Training with C2S}
\label{sec:training}

\vspace{-1pt}\paragraph{Post-training C2S on image and world-action models.}
Post-training (PT) C2S on Ideogram~4 with LoRA~\cite{hu2022lora} for 1,000 steps using only 2,000 images from Aesthetic-Train-V2~\cite{zhang2025ultra} improves six of eight quality metrics over training-free inference while retaining a $12.8\times$ denoising speedup at $\eta=0.1$ (Table~\ref{tab:posttrain}).
With the same post-training, C2S-PT outperforms Full-Dense-PT and SPEED-PT on all four human preference metrics, scoring 11.61 on HPSv3 versus 11.18 and 11.40, while being over $3\times$ faster than SPEED-PT.
We hypothesize that the slight declines in CLIP-IQA$+$ and MUSIQ relative to training-free C2S stem from the training images, and C2S-PT still outperforms Full-Dense-PT on both.
At $\eta=0.7$, where training-free C2S loses quality, post-training restores quality to match training-free C2S at $\eta=0.1$ while increasing the speedup to $13.3\times$.

\begin{table}[t]
    \centering
  \caption{\textbf{Post-training C2S on Ideogram~4~\cite{ideogram-4-2026}.} Post-trained (PT) methods use LoRA~\cite{hu2022lora} on Aesthetic-Train-V2~\cite{zhang2025ultra} at $4096^2$ for equal training steps, and all PT and training-free (TF) methods generate at $4096^2$ with the default 48 denoising steps (no step reduction).
    Metrics follow Table~\ref{tab:latent_image_main}, and highlighting compares all rows per block.
    C2S-PT outperforms Full-Dense-PT and SPEED-PT on all four human preference metrics while being faster, and improves quality ($\eta=0.1$) and efficiency ($\eta=0.7$) of C2S-TF.}
  \label{tab:posttrain}
  \setlength{\tabcolsep}{3pt}
  \setlength{\aboverulesep}{0pt}
  \setlength{\belowrulesep}{0pt}
  \renewcommand{\arraystretch}{1.05} \resizebox{\columnwidth}{!}{\begin{tabular}{l ccccccccc}
    \toprule
    Method & Spd.$\uparrow$ & HP3$\uparrow$ & HP2.1$\uparrow$ & IR$\uparrow$ & PS$\uparrow$ & CQA+$\uparrow$ & MSQ$\uparrow$ & VQA$\uparrow$ & CLIP$\uparrow$ \\
    \midrule
    C2S-TF ($\eta = 0.1$) & \best{12.8$\times$} & 11.08 & 0.286 & 0.960 & 22.76 & \best{0.602} & \best{45.68} & \second{0.947} & 32.92 \\
    Full-Dense-PT & 1.0$\times$ & 11.18 & 0.284 & 1.023 & 22.83 & 0.554 & 40.99 & 0.945 & \second{33.25} \\
    SPEED-PT & \second{4.1$\times$} & \second{11.40} & \second{0.291} & \second{1.070} & \second{22.90} & \second{0.584} & 44.64 & \best{0.949} & \best{33.51} \\
    \textbf{C2S-PT} ($\eta = 0.1$) & \best{12.8$\times$} & \best{11.61} & \best{0.295} & \best{1.104} & \best{22.93} & 0.576 & \second{44.67} & \best{0.949} & 33.21 \\
    \midrule
    C2S-TF ($\eta = 0.7$) & \best{13.3$\times$} & \second{10.37} & \second{0.276} & \second{0.679} & \second{22.23} & \best{0.608} & \best{44.60} & \second{0.932} & \second{32.40} \\
    \textbf{C2S-PT} ($\eta = 0.7$) & \best{13.3$\times$} & \best{11.33} & \best{0.290} & \best{0.980} & \best{22.76} & \second{0.576} & \second{44.13} & \best{0.942} & \best{33.10} \\
    \bottomrule
  \end{tabular}}
   \vspace{-8pt} \end{table}

\begin{figure}[t]
  \captionsetup{skip=3pt}
    \centering
  \includegraphics[width=\columnwidth]{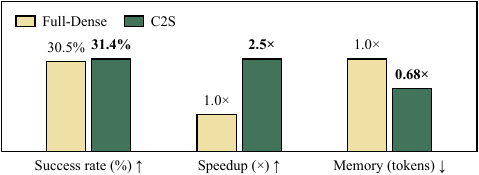}
  \caption{\textbf{C2S on world-action models with LingBot-VA~\cite{LiL-RSS-26}.} Both Full-Dense and C2S are post-trained for the same number of steps on RoboMME~\cite{dai2026robomme}. Across all 16 tasks, C2S maintains a comparable task success rate, runs $2.5\times$ faster, and uses only 68\% of the Full-Dense memory tokens.}
  \label{fig:task_success}
   \vspace{-10pt} \end{figure}

 For world-action models, we post-train LingBot-VA~\cite{LiL-RSS-26} with its native Full-Dense configuration and with C2S, both for 5,000 steps on RoboMME~\cite{dai2026robomme} (Figs.~\ref{fig:teaser} and~\ref{fig:task_success}).
Across 16 tasks with 50 episodes each, C2S achieves a mean success rate similar to Full-Dense (31.4\% \vs\ 30.5\%) with a $2.5\times$ speedup.
As lower-resolution steps do not need full-resolution history and higher-resolution steps only attend to local temporal frames, C2S uses 32\% fewer memory tokens over the same history, suggesting it could perform longer-horizon tasks more efficiently under a fixed memory budget.

\begin{figure}[t]
  \centering
  \captionsetup{skip=0pt}
  \includegraphics[width=0.92\columnwidth]{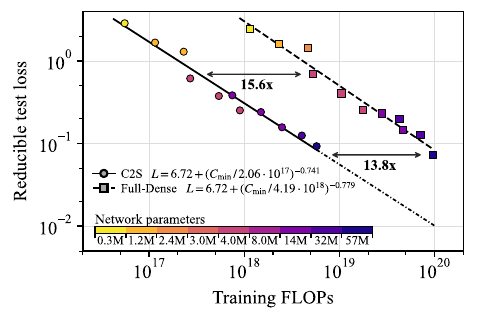}\caption{\textbf{Compute-efficient pre-training with C2S.} We train DiTs of different parameter sizes from scratch with C2S (circles) and Full-Dense (squares), and fit compute-scaling curves~\citep{henighan2020scaling} relating the reducible negative-ELBO test loss to $C_{\min}$, the minimum training FLOPs needed to reach it. The two methods scale similarly, while C2S matches the Full-Dense test loss with up to $15.6\times$ less compute, and $13.8\times$ less at the largest model with $D=512$.}
  \label{fig:pretraining_scaling}
  \vspace{-10pt} \end{figure}

\vspace{-4pt}\paragraph{C2S pre-training.}
We train DiTs from 0.3M to 57M parameters on Aesthetic-Train-V2 at $4096^2$ with both C2S and Full-Dense, determining our coarse and sparse schedules from the power spectrum of the training latents encoded with the same VAE as Ideogram~4~\cite{ideogram-4-2026}.
Following Henighan \etal~\cite{henighan2020scaling}, we fit compute-scaling curves relating reducible test loss to training FLOPs (Fig.~\ref{fig:pretraining_scaling}), where the test loss is the negative evidence lower bound (ELBO)~\cite{kingma2021variational} on held-out data.
The two methods demonstrate similar scaling behavior (fitted exponents $-0.741$ \vs\ $-0.779$), while C2S matches the Full-Dense test loss with up to $15.6\times$ less compute, and still $13.8\times$ less at our largest model with $D=512$.
C2S thus offers a promising pathway for compute-efficient pre-training directly on high-resolution images and videos, which are typically reserved for the post-training stage~\cite{esser2024scaling,wan2025}.
While our limited data and compute cannot establish the trend at larger scales, upon extrapolation, the two fits would cross only beyond $10^{40}$ FLOPs.

 \subsection{Ablations}
\label{sec:ablations}
All three ablations need fewer denoising steps to match the runtime of C2S, as C2S (no attention) retains the full attention cost at high resolution and the other two retain the second term in Eq.~\eqref{eq:block_flops}.
They thus yield lower quality than C2S (Tables~\ref{tab:latent_image_main} and~\ref{tab:latent_video_main}), while C2S matches the Full-Dense generation quality.
Both coarse and sparse schedules are therefore required for high generation quality at high speedups.
C2S (no attention) outperforms SPEED~\cite{xiao2026spectral} at similar or higher speedups, showing the benefit of our generalized spatiotemporal coarse schedule without predefined resolution stages.

 \section{Discussion}
\label{sec:discussion}
Our results suggest that Coarse-to-Sparse Diffusion is a promising approach that accelerates pre-trained diffusion models training-free without architectural modification, and extends to post-training and compute-efficient pre-training.
Leveraging the spectral autoregression and attention localization behaviors of diffusion models, our framework determines principled spatiotemporal coarse and sparse schedules from the power spectrum, delivering significant speedups while preserving high generation quality.

\vspace{-4pt}\paragraph{Limitations and future work.}
Despite these advantages, our coarse and sparse schedules are determined from the average power spectrum and shared across all samples for hyperparameter simplicity, motivating content- or prompt-adaptive schedules.
Due to compute constraints, our pre-training experiments are limited to image models of modest scale, and we leave larger-scale pre-training and training bidirectional video models with C2S to future work.

\vspace{-4pt}\paragraph{Conclusion.}
Diffusion models do not require full token computation and interactions at every denoising step.
We believe the principled, spectrum-aware allocation of computation in C2S is key to continuing the scaling of diffusion models toward longer, higher-fidelity content in image and video generation, robotics, and beyond.
 
\section*{Acknowledgments}
Howard Xiao is supported by the Stanford Graduate Fellowship (SGF).
We thank Kiyohiro Nakayama, Hansheng Chen, Javad Rajabi, and Zichun Xu for helpful discussions.

{
    \small
    \bibliographystyle{ieeenat_fullname}

}

\clearpage
\onecolumn
\appendix
\setcounter{figure}{0}
\renewcommand{\thefigure}{S\arabic{figure}}
\renewcommand{\theHfigure}{S\arabic{figure}}
\setcounter{table}{0}
\renewcommand{\thetable}{S\arabic{table}}
\renewcommand{\theHtable}{S\arabic{table}}
\setcounter{equation}{0}
\renewcommand{\theequation}{S\arabic{equation}}
\renewcommand{\theHequation}{S\arabic{equation}}
\makeatletter
\renewcommand*{\l@subsection}{\@dottedtocline{2}{1.5em}{2.6em}}
\def\numberline#1\hskip -1em.~{\hb@xt@\@tempdima{#1\hfil}}
\makeatother
\startcontents[supplement]
\begin{center}
  \Large
  \textbf{\thetitle}\\
  \vspace{0.5em}Supplementary Material\\
\end{center}
\printcontents[supplement]{l}{1}{\section*{Contents}}
\clearpage

\section{Supporting Definitions and Proofs for Sec.~4.1--Sec.~4.2}
\label{sec:supp_derivations}
Sec.~4.1 and Sec.~4.2 determine the coarse and sparse schedules from the power spectrum $P_\omega$, through the activation time and the uncertainty of each frequency.
Below we provide the supporting definitions and detailed proofs.

\subsection{Setup and Assumptions}
\label{sec:supp_setup}
Following the definitions in Sec.~3.3 and Eq.~(4), we denote $x_0^{(\omega)}$ as the coefficient of the data $\mathbf{x}_0$ at frequency $\omega$.
As $\Phi$ is orthonormal, the noise coefficient $\epsilon^{(\omega)}\sim\mathcal{N}(0,1)$ in Eq.~(4).
The derivations below use the following two assumptions.
\begin{itemize}
  \item \textbf{Assumption 1.}
  Each clean coefficient follows a Gaussian distribution with variance $P_\omega$, \ie, $x_0^{(\omega)}\sim\mathcal{N}(0,P_\omega)$.
  This assumption is adopted from Xiao \etal~\cite{xiao2026spectral} and provides a second-moment approximation, based on the power spectrum measured on centered data, that decouples the frequencies and makes the Bayes-optimal velocity and $x_0^{(\omega)}$ predictions analytically tractable.
  \item \textbf{Assumption 2.}
  The power spectrum follows the power law in Eq.~(3), $P_\omega=A|\omega|^{-\beta}$ with $A,\beta>0$, for all nonzero frequencies.
\end{itemize}

\subsection{Coarse Resolution Schedule (Sec.~4.1)}
\label{sec:supp_coarse_schedule}

We show that our spatiotemporal coarse resolution schedule in Eq.~(7) recovers the resolution transition times of Xiao \etal~\cite{xiao2026spectral} as a special case.
These transition times are defined for $S$ predefined spatial resolution stages $0<s_1<\cdots<s_S=1$ at full temporal resolution, where the transition from stage $i$ to stage $i+1$ occurs at the activation time of the frequency at the Nyquist limit of stage $i$.

\begin{proposition}[Predefined resolution stages as a special case of the coarse schedule]
Let $\mathcal{S}_{\mathrm{sp}}=\{s_1,\dots,s_S\}$ and $\mathcal{S}_{\mathrm{tm}}=\{1\}$.
Under the power law in Eq.~(3), the coarse schedule in Eq.~(7) changes the spatial resolution from $s_i$ to $s_{i+1}$ at
\begin{equation}
    t_i^*=t^{\mathrm{sp}}_{\omega_{\mathrm{Nyq}}(s_i)},
    \qquad i=1,\dots,S-1,
    \label{eq:supp_stage_transition}
\end{equation}
which is the transition time given in~\cite{xiao2026spectral}.
\end{proposition}

\begin{proof}[\normalfont\bfseries Proof]
As $\mathcal{S}_{\mathrm{tm}}=\{1\}$, we have $s_{\mathrm{tm}}^*(t)=1$.
For a given error tolerance $\delta$, since the activation time in Eq.~(5) strictly increases with $P_\omega$, and $P_\omega$ strictly decreases with $|\omega|$ under Assumption~2, the activation time strictly decreases with $|\omega|$.
In other words, lower frequencies reach their activation times earlier in denoising than higher frequencies.
By Eq.~(6), we then have $\omega_{\max}(t)<\omega_{\mathrm{Nyq}}(s_i)$ if and only if $t>t_i^*$.
As $\omega_{\mathrm{Nyq}}(s_i)$ increases with $i$, the times in Eq.~\eqref{eq:supp_stage_transition} satisfy $t_1^*>\cdots>t_{S-1}^*$, and Eq.~(7) then becomes
\begin{equation}
    s_{\mathrm{sp}}^*(t)=s_i
    \quad\text{for}\quad t\in(t_i^*,\,t_{i-1}^*],
    \label{eq:supp_stage_schedule}
\end{equation}
with $t_0^*=1$ and $t_S^*=0$.
The resolution thus changes from $s_i$ to $s_{i+1}$ at $t_i^*$, which recovers the transition time in Eq.~\eqref{eq:supp_stage_transition}.
\end{proof}

\subsection{Sparse Attention Schedule (Sec.~4.2)}
\label{sec:supp_sparse_schedule}
In our context, sparse refers specifically to \emph{localized} attention within a window around each token.
Below, we restate and prove the proposition and the corollary of Sec.~4.2, which lead to our spatiotemporal sparse schedule in Eq.~(12).

\begin{proposition}[Highest $\eta$-resolved frequency]
Under the power law in Eq.~(3), the highest $\eta$-resolved frequency at timestep $t$, $\omega_{\eta}(t):=\max\bigl\{|\omega|:U_\omega(t)\leq\eta\bigr\}$, is
\begin{equation}
    \omega_{\eta}(t)=\left[\frac{A\eta}{\sigma_t^2(1-\eta)}\right]^{1/\beta}.
    \tag{10}
\end{equation}
\end{proposition}

\begin{proof}[\normalfont\bfseries Proof]
We first derive a closed form for the uncertainty $U_\omega(t)$.
Dividing Eq.~(4) by $1-t$ gives, for $t\in(0,1)$,
\begin{equation}
  y_t^{(\omega)}:=\frac{x_t^{(\omega)}}{1-t}=x_0^{(\omega)}+\sigma_t\,\epsilon^{(\omega)},
  \label{eq:supp_equivalent_observation}
\end{equation}
where $\sigma_t=t/(1-t)$ is the effective noise level of Sec.~4.2.
Under Assumption~1, the coefficient $x_0^{(\omega)}$ depends on $\mathbf{x}_t$ only through $x_t^{(\omega)}$, so the posterior variance in Eq.~(9) is the variance of $x_0^{(\omega)}$ given $x_t^{(\omega)}$, or equivalently given $y_t^{(\omega)}$.
We have $x_0^{(\omega)}\sim\mathcal{N}(0,P_\omega)$ and, by Eq.~\eqref{eq:supp_equivalent_observation}, $y_t^{(\omega)}\mid x_0^{(\omega)}\sim\mathcal{N}\bigl(x_0^{(\omega)},\sigma_t^2\bigr)$.
Then, by Bayes' rule, the posterior of $x_0^{(\omega)}$ given $y_t^{(\omega)}$ is
\begin{equation}
\begin{aligned}
  p(x_0^{(\omega)}\mid y_t^{(\omega)})
  &=\frac{p(y_t^{(\omega)}\mid x_0^{(\omega)})\,p(x_0^{(\omega)})}{p(y_t^{(\omega)})}\\
  &=\frac{1}{p(y_t^{(\omega)})}\cdot\frac{1}{\sqrt{2\pi\sigma_t^2}}\exp\!\left(-\frac{(y_t^{(\omega)}-x_0^{(\omega)})^2}{2\sigma_t^2}\right)\cdot\frac{1}{\sqrt{2\pi P_\omega}}\exp\!\left(-\frac{\bigl(x_0^{(\omega)}\bigr)^2}{2P_\omega}\right)\\
  &\propto\exp\!\left[-\frac{1}{2}\left(\frac{\bigl(x_0^{(\omega)}\bigr)^2}{P_\omega}+\frac{(y_t^{(\omega)}-x_0^{(\omega)})^2}{\sigma_t^2}\right)\right].
\end{aligned}
  \label{eq:supp_posterior_bayes}
\end{equation}
Then, completing the square in $x_0^{(\omega)}$ gives
\begin{equation}
  p(x_0^{(\omega)}\mid y_t^{(\omega)})\;\propto\;
  \exp\!\left[-\frac{\Bigl(x_0^{(\omega)}-\dfrac{P_\omega}{P_\omega+\sigma_t^2}\,y_t^{(\omega)}\Bigr)^{2}}{2\,\dfrac{P_\omega\sigma_t^2}{P_\omega+\sigma_t^2}}\right],
  \label{eq:supp_posterior_gaussian}
\end{equation}
where the right-hand side is a Gaussian with mean $\frac{P_\omega}{P_\omega+\sigma_t^2}\,y_t^{(\omega)}$ and variance $\frac{P_\omega\sigma_t^2}{P_\omega+\sigma_t^2}$.
Thus, following Eq.~(9), the uncertainty $U_\omega(t)$, which is the posterior variance divided by the prior variance $P_\omega$, is
\begin{equation}
  U_\omega(t)=\frac{\sigma_t^2}{P_\omega+\sigma_t^2}=1-H_\omega(t).
  \label{eq:supp_uncertainty}
\end{equation}

By Eq.~\eqref{eq:supp_uncertainty} and the power law of Assumption~2, the uncertainty $U_\omega(t)$ increases with $|\omega|$, so, treating $|\omega|$ as continuous, $\omega_\eta(t)$ satisfies $U_{\omega_\eta(t)}(t)=\eta$.
Solving for this frequency gives $P_{\omega_\eta(t)}=\frac{1-\eta}{\eta}\,\sigma_t^2$, which then gives Eq.~(10).
\end{proof}

\begin{corollary}[Wiener kernel extent]
The wavelength of the highest $\eta$-resolved frequency at timestep $t$ is proportional to the Wiener kernel's extent:
\begin{equation}
    \frac{1}{\omega_\eta(t)}
    =\left(\frac{1-\eta}{\eta}\right)^{1/\beta}L(t),
    \tag{11}
\end{equation}
where $L(t)=(\sigma_t^2/A)^{1/\beta}$ sets the kernel's extent, the distance over which it assigns substantial weight to nearby inputs~\cite{hunt2026exact}.
\end{corollary}

\begin{proof}[\normalfont\bfseries Proof]
Under the power law of Assumption~2, the Wiener gain in Eq.~(8) is
\begin{equation}
  H_\omega(t)=\frac{P_\omega}{P_\omega+\sigma_t^2}=\frac{1}{1+\bigl(|\omega|\,L(t)\bigr)^{\beta}},
  \label{eq:supp_wiener_gain_scaling}
\end{equation}
which depends on $\omega$ and $t$ only through the product $|\omega|\,L(t)$.
By the scaling property of the Fourier transform, the kernel corresponding to this filter keeps the same shape at every timestep and only changes its width in proportion to $L(t)$, so $L(t)$ sets its extent.
Taking the reciprocal of Eq.~(10) and separating the factors that depend on $\eta$ from those that depend on $t$, we obtain
\begin{equation}
  \frac{1}{\omega_\eta(t)}
  =\left[\frac{\sigma_t^2(1-\eta)}{A\eta}\right]^{1/\beta}
  =\left(\frac{1-\eta}{\eta}\right)^{1/\beta}\Bigl(\frac{\sigma_t^2}{A}\Bigr)^{1/\beta}
  =\left(\frac{1-\eta}{\eta}\right)^{1/\beta}L(t).
  \qedhere
\end{equation}
\end{proof}

\clearpage
\section{Additional Implementation Details (Sec.~5)}
\label{sec:supp_implementation}
\subsection{Power Spectra}
\label{sec:supp_power_spectra}
We measure the power spectrum $P_\omega$ (Eq.~(3)) on centered clean latents before they are reshaped into tokens, by taking the model's VAE posterior mean for each image and video and normalizing it with the VAE's normalization statistics.
For images, we use 10,000 images from Aesthetic-Train-V2~\cite{zhang2025ultra} exceeding $4096^2$ resolution and center-crop them to $4096^2$.
We apply an orthonormal 2D Fourier transform~\cite{fourier1822theorie} and average across channels, radial bins, and images.
We then fit the power law from Eq.~(3) using least squares from frequency $1$ to the Nyquist limit of the latent grid corresponding to $4096^2$ pixel resolution.
As Ideogram~4, FLUX~3, and FLUX.2 Klein share the same VAE, we use this single fit for all image experiments.
As our pre-training experiments use the same VAE (Sec.~\ref{sec:supp_pretraining_details}), they also use this fit.

For videos, we measure the spatial spectrum $P_\omega^{\mathrm{sp}}$ as for images on each latent frame, averaging additionally over frames, and the temporal spectrum $P_\nu^{\mathrm{tm}}$ with an orthonormal 1D Fourier transform along the temporal axis, averaging over spatial positions, channels, and videos.
Using 1,000 videos from OpenVid-1M~\cite{nan2025openvid}, we fit the power law from Eq.~(3) to each spectrum separately using least squares, from frequency $1$ to the Nyquist limits of the latent grid corresponding to 5-second, 16~FPS videos at 960p resolution.
For world-action models, we measure the spatial and temporal spectra in the same way on the LingBot-VA~\cite{LiL-RSS-26} VAE latents of all 1,600 demonstrations in the RoboMME~\cite{dai2026robomme} training set, at the default resolution and length of each video, and fit a power law for each of the spatial and temporal domains.

The fitted coefficients $A$ and $\beta$ are fixed before generation and plugged into Eq.~(7) and Eq.~(12) to calculate our spatiotemporal coarse and sparse schedules, respectively.
We use the same coefficients across resolutions.
Distilled and post-trained models use the coefficients of their base models.
We report the fitted $A$ and $\beta$ in Table~\ref{tab:supp_power_law_coefficients} below.

\begin{table}[!h]
  \centering
  \caption{\textbf{Fitted power-law coefficients for image and video latents used in our experiments.}}
  \label{tab:supp_power_law_coefficients}
  \small
  \begin{tabular}{l c c c c}
    \toprule
    Type & $A^{\mathrm{sp}}$ & $\beta^{\mathrm{sp}}$ & $A^{\mathrm{tm}}$ & $\beta^{\mathrm{tm}}$ \\
    \midrule
    Images (Tables~1,~3,~4,~\ref{tab:supp_latent_image_main},~\ref{tab:supp_latent_image_flux3_50},~\ref{tab:supp_latent_image_2k},~\ref{tab:supp_compatibility_distillation},~\ref{tab:supp_compatibility_feature_caching}, and~\ref{tab:supp_attention_kernels}, Figure~8) & 698.33 & 1.48 & N/A & N/A \\
    Videos (Tables~2,~3,~\ref{tab:supp_latent_video_a14b},~\ref{tab:supp_compatibility_distillation_video}, and~\ref{tab:supp_compatibility_feature_caching_video}) & 1392.95 & 2.50 & 9.96 & 1.13 \\
    World-action models (Figures~7 and~\ref{fig:supp_success_per_suite}) & 11.01 & 1.89 & 12.45 & 0.88 \\
    \bottomrule
  \end{tabular}
\end{table}
 
\subsection{Hyperparameters}
\label{sec:supp_hyperparameters}
C2S requires only two hyperparameters for its spatiotemporal coarse and sparse schedules, namely the error tolerance $\delta$ of the coarse schedule (Eq.~(5)) and the uncertainty threshold $\eta$ of the sparse schedule (Eq.~(10)).
We report the values used in each experiment in Table~\ref{tab:supp_hyperparameters} below.
We choose $\delta$ and $\eta$ for each model on a small set of prompts that is disjoint from the evaluation prompts.
Together with the fitted coefficients in Table~\ref{tab:supp_power_law_coefficients}, they set the coarse and sparse schedules through Eq.~(7) and Eq.~(12).
All C2S ablations use the same $\delta$ and $\eta$ as the corresponding full C2S run, whenever applicable.
For image experiments, we fix $\mathcal{S}_{\mathrm{sp}}=[0.25,1]$, and for video experiments, we fix $\mathcal{S}_{\mathrm{tm}}=[0.5,1]$ and $\mathcal{S}_{\mathrm{sp}}=[2/3,1]$ at 720p and $[0.5,1]$ at 960p, which keeps the lowest spatial resolution at 480p, the lowest resolution that WAN~2.2 supports.
Unlike SPEED~\cite{xiao2026spectral}, C2S uses no predefined discrete resolution stages within these ranges unless otherwise specified.
For LingBot-VA~\cite{LiL-RSS-26}, due to its autoregressive nature, we do not apply temporal progressive resolution and fix $\mathcal{S}_{\mathrm{tm}}=\{1\}$, and set $\mathcal{S}_{\mathrm{sp}}=[0.5,1]$.
We also cap the attention window from below, so that it always contains at least as many tokens as the latent at the lowest resolution scale.

\begin{table}[!h]
  \centering
  \caption{\textbf{Error tolerance $\delta$ and uncertainty threshold $\eta$ used in our experiments.} Experiments from the main paper are listed first, followed by those that appear only in the supplementary material.}
  \label{tab:supp_hyperparameters}
  \small
  \begin{tabular}{l c c}
    \toprule
    Experiment & $\delta$ & $\eta$ \\
    \midrule
    Ideogram~4, $4096^2$ (Tables~1,~\ref{tab:supp_latent_image_main}, and~\ref{tab:supp_attention_kernels}) & 0.1 & 0.1 \\
    FLUX~3 Image Klein Base, $4096^2$ (Tables~1,~\ref{tab:supp_latent_image_main},~\ref{tab:supp_latent_image_flux3_50}, and~\ref{tab:supp_attention_kernels}) & 0.01 & 0.3 \\
    WAN~2.2 A14B, 720p and 960p (Tables~2 and~\ref{tab:supp_latent_video_a14b}) & 0.005 & 0.1 \\
    FLUX~3 Image Klein distilled, $4096^2$ (Tables~3 and~\ref{tab:supp_compatibility_distillation}) & 0.05 & 0.3 \\
    WAN~2.2 A14B distilled, 720p (Tables~3 and~\ref{tab:supp_compatibility_distillation_video}) & 0.005 & 0.1 \\
    Ideogram~4 post-training, $4096^2$ (Table~4) & 0.1 & 0.1, 0.7 \\
    LingBot-VA (Figure~7) & 0.05 & 0.3 \\
    DiT pre-training, $4096^2$ (Figure~8) & 0.1 & 0.1 \\
    \midrule
    Ideogram~4, $2048^2$ (Table~\ref{tab:supp_latent_image_2k}) & 0.1 & 0.1 \\
    FLUX.2 Klein distilled, $2048^2$ (Table~\ref{tab:supp_compatibility_distillation}) & 0.01 & 0.7 \\
    Ideogram~4 with feature caching, $4096^2$ (Table~\ref{tab:supp_compatibility_feature_caching}) & 0.1 & 0.1 \\
    WAN~2.2 A14B with feature caching, 720p (Table~\ref{tab:supp_compatibility_feature_caching_video}) & 0.005 & 0.1 \\
    \bottomrule
  \end{tabular}
\end{table}
 
\subsection{Attention Kernels}
\label{sec:supp_attention_implementation}
The sparse schedule of Eq.~(12) only prescribes the size of the attention window, so any kernel that lets each token attend to at least this window can realize it, and we use the fastest kernel we found for each modality.
For images, we use FlashAttention~\cite{dao2022flashattention}, which supports a 1D sliding window along the flattened token sequence.
We flatten the image tokens in row-major or column-major order, alternating between the two at every denoising step, and set the 1D window to span $a(t)$ tokens on its shorter side.
We show in Sec.~\ref{sec:supp_results_ablations} (Table~\ref{tab:supp_attention_kernels}) that FlashAttention in this case is faster in practice than the 2D neighborhood attention kernel of NATTEN~\cite{hassani2026generalized}, owing to its highly optimized implementation.
For videos and world-action models, a 1D window along the flattened sequence would have to span entire frames, so we instead use the 3D neighborhood attention kernel of NATTEN, NA3D~\cite{hassani2026generalized}, to implement our spatiotemporal sparse schedule with a window of $a^{\mathrm{tm}}(t)\times a^{\mathrm{sp}}(t)\times a^{\mathrm{sp}}(t)$ tokens.
In both cases, C2S is compatible with existing attention kernels as they are and does not rely on any customized kernel.
Image and video tokens also attend in full to the condition tokens, such as text and action tokens, and vice versa.

\subsection{Baselines and Time Matching}
\label{sec:supp_baselines}
All baselines share the base model, prompts, seed, and timing protocol of Sec.~\ref{sec:supp_evaluation_protocol}, and differ only in the acceleration method and the number of denoising steps.
With fewer steps, each baseline uses the base model's default noise schedule evaluated at that number of steps, unless the method prescribes its own.
We include only baselines that run on our NVIDIA B200 GPUs, which use the sm\_100 CUDA architecture.
For example, we exclude SpargeAttention~\cite{zhang2025spargeattention}, as its customized CUDA kernel does not support the B200.
The C2S ablations are discussed in detail in Sec.~\ref{sec:supp_results_ablations}.

\paragraph{Full-Dense (step-reduced).}
We run the unmodified model with full resolution and dense attention at fewer denoising steps.

\paragraph{RALU~\cite{jeong2026training}.}
We use the official three-stage pipeline with its default level-4 settings, and recompute the schedule of each stage from the default noise schedule of each model.

\paragraph{JiT~\cite{sun2026just}.}
We use the official pipeline with its default token ratios and blending.
Stages switch at the noise levels of the official 18-step schedule, so the switch points are preserved at other step counts.

\paragraph{SPEED~\cite{xiao2026spectral}.}
We use $S=3$ resolution stages at $0.25$, $0.5$, and $1.0$ of the target resolution for both 2K and 4K image generation, and $S=2$ stages for video generation, at 480p and then the target resolution, with dense attention.
SPEED shares the power-law fit and threshold $\delta$ used by C2S.

\paragraph{DiTFastAttn~\cite{yuan2024ditfastattn}.}
As the official code does not support the models we use, we re-implement the method, with its greedy per-layer and per-step calibration at a threshold of $0.05$ on prompts disjoint from the evaluation set.
Sharing across guidance branches is applied only on FLUX~3, as the two branches of Ideogram~4 are separate networks.

\paragraph{AReA~\cite{rajabi2026area}.}
We use the official schedule, tiling, and bridge code with its default settings, and integrate it into Ideogram~4 and FLUX~3.

\paragraph{Jenga~\cite{zhang2025trainingfree}.}
We use the official code on WAN~2.2 A14B with both progressive resolution and attention carving, without feature caching.
The resolution switch step is scaled with the number of denoising steps.
Its attention carving runs on the block-sparse attention kernel from its official code, unchanged.

\paragraph{SVG2~\cite{yang2026sparse}.}
We use the official code and its WAN settings on both the high-noise and low-noise experts of WAN~2.2 A14B.
Its sparse attention runs on the FlashInfer~\cite{ye2025flashinfer} block-sparse kernel, and its per-video clustering is included in the denoising time.

\paragraph{RadialAttention~\cite{li2026radial}.}
We use the official block-sparse attention on both experts of WAN~2.2 A14B in its training-free form, without the LoRA fine-tuning that the official release also offers.
It runs on the FlashInfer block-sparse kernel, the default backend of the official code.

\paragraph{Time matching.}
We run each baseline at the smallest number of denoising steps whose denoising time is at least that of C2S, so that no baseline is given less time than C2S.
Step counts are chosen from short timing runs on one NVIDIA B200 GPU, and the reported times are then measured on the full evaluation set.
As the runtime of a method may not scale linearly with its number of denoising steps due to its specific design, Tables~1 and~2 and Tables~\ref{tab:supp_latent_image_main},~\ref{tab:supp_latent_image_2k}, and~\ref{tab:supp_latent_video_a14b} report each baseline at its closest time-matching point to C2S.

\subsection{Timing and Evaluation Protocol}
\label{sec:supp_evaluation_protocol}
\paragraph{Image generation.}
We time the denoising loop on one NVIDIA B200 GPU with batch size 1, covering every transformer call in both guidance branches and all overhead added by each specific baseline, and excluding text encoding and VAE decoding.
We report the mean time over all generated images, and FLOPs are counted over the same denoising loop, with attention counted only over the token pairs that are computed.
We follow the default setting of 48 denoising steps for Ideogram~4~\cite{ideogram-4-2026} and 50 denoising steps for FLUX~3 Image Klein Base~\cite{flux3}.
We generate one image per prompt with a fixed seed, using 500 prompts from Aesthetic-Eval~\cite{zhang2025ultra} at $4096^2$ and all 2,781 prompts at $2048^2$.
FLUX.2 Klein~\cite{flux2klein} and all distilled models use their default numbers of denoising steps and inference settings, and every image experiment uses the prompts above for its resolution.
For each model, all methods generate from the same set of expanded prompts, obtained once with the default prompt expander modules for Ideogram~4 and FLUX~3, while all prompt-based metrics are computed against the original prompts.
All image metrics are evaluated with their official checkpoints and default settings, which are the same for every baseline, and we report the CLIP score multiplied by 100.
MUSIQ and CLIP-IQA$+$ are evaluated on each image at its native resolution.
Post-trained models are evaluated with the same protocol as their base models, and the evaluation of our pre-training experiments is described in Sec.~\ref{sec:supp_pretraining_details}.

\paragraph{Video generation.}
WAN~2.2 T2V A14B~\cite{wan22a14b} generates 81 frames at 16~FPS with 40 denoising steps, at $720\times1280$ and $960\times1664$ resolutions.
We generate one video for each of 200 prompts and time the denoising loop in the same way as for images.
We evaluate with VBench~\cite{huang2024vbench} using its default checkpoints and frame sampling.
Following VBench, the quality score (Qual.) in Table~2 min-max normalizes SC, BC, FL, and MS, weights DD by $0.5$, and divides the weighted sum of AQ, IQ, SC, BC, FL, MS, and DD by $6.5$.

\paragraph{World-action models.}
We evaluate on the official RoboMME~\cite{dai2026robomme} test split with its fixed seeds, using 50 episodes for each of the 16 tasks.
Following the success criterion of the RoboMME environment, an episode succeeds if the environment reports success within 1,300 control steps and fails otherwise.
LingBot-VA~\cite{LiL-RSS-26} takes front and wrist views at $256\times256$ resolution and predicts 16 actions per call, using 25 video and 50 action denoising steps.
As the policy runs in closed loop with the simulator, we report the end-to-end wall-clock time per control step.
We measure the wall-clock time of each full episode, and divide the total time of all 800 evaluation episodes by their total number of control steps.
This time includes text encoding, the VAE encoding of the observations, the update of the history with them, the video and action denoising loops, and the simulator.
The speedup in Figure~7 is the ratio of this time between Full-Dense and C2S.
Figure~7 also compares memory tokens, which we count as the clean video history tokens that each prediction attends to, summed over all 800 evaluation episodes and computed for both methods on the same rollouts.
Full-Dense keeps every history frame at full resolution, while C2S keeps the history older than its temporal attention window in $2\times2$-pooled form (Sec.~\ref{sec:supp_training_details}), which takes a quarter of the tokens.

\subsection{Post-training Details}
\label{sec:supp_training_details}
\paragraph{Post-training image models with C2S.}
For Table~4, we post-train Ideogram~4 with a LoRA~\cite{hu2022lora} of rank 32 ($\alpha=32$) on the attention projections and feed-forward layers, keeping the base transformer, text encoder, and VAE frozen.
The training inputs and velocity targets follow Eq.~(13), and the LoRA is shared by the conditional and unconditional branches and trained on the average of their two losses.
We train a separate LoRA for each $\eta$ in Table~4.
We train for 1,000 steps on 2,000 images at $4096^2$ resolution from Aesthetic-Train-V2~\cite{zhang2025ultra}, with timesteps sampled from a logit-normal distribution and captions from Ideogram's magic prompt module~\cite{ideogram-4-2026}.
We use AdamW with a learning rate of $10^{-4}$, 100 warm-up steps followed by cosine decay to $10^{-5}$, a weight decay of $10^{-4}$, and gradient clipping at 1, with an effective batch size of 8 on 8 NVIDIA B200 GPUs.
Full-Dense-PT and SPEED-PT use the same LoRA configuration, training data, optimizer settings, and number of training steps, with the standard velocity target for Full-Dense-PT and the stage-wise velocity target from~\cite{xiao2026spectral} for SPEED-PT.
At inference, for all three methods, we apply the same LoRA to both the conditional and unconditional branches at strength 0.3, and merge it into the model weights so that it adds no latency.

\paragraph{Post-training world-action models with C2S.}
For Figure~7, we perform full post-training of LingBot-VA~\cite{LiL-RSS-26}, starting from the released LingBot-VA base model and updating all transformer parameters without LoRA, on the RoboMME~\cite{dai2026robomme} training set, which has 16 tasks and 1,600 demonstrations, for 5,000 steps with both Full-Dense and C2S.
Full-Dense follows the default training recipe of LingBot-VA, which uses AdamW with a constant learning rate of $10^{-4}$ after 10 warm-up steps, a weight decay of 0.1, a condition dropout of 0.1, and an effective batch size of 8 on 8 NVIDIA B200 GPUs.
C2S follows the same recipe and changes the training inputs and velocity targets, which follow Eq.~(13).
For the history frames used in C2S training, tokens at the lower resolution attend to $2\times2$-pooled keys and values of the clean history.
As full-resolution tokens cannot attend to history older than the temporal attention window at the first full-resolution step, we keep older history frames only in their $2\times2$-pooled form.
Whether a history frame is attended to is decided per chunk of 4 latent frames, with at least the two most recent chunks of history always attended to.

\subsection{Pre-training Details}
\label{sec:supp_pretraining_details}
\paragraph{Models and data.}
For Figure~8, we pre-train DiTs~\cite{peebles2023scalable} from random initialization for text-to-image generation at $4096^2$ resolution with both Full-Dense and C2S.
Full-Dense and C2S share the same architecture at every model size, and we scale the model size by varying the number of blocks from 4 to 12 and the hidden size from 64 to 512, which gives 0.3M to 57M parameters in the transformer blocks.
Each model operates on the latents of the frozen Ideogram~4 VAE~\cite{ideogram-4-2026} with its default patch size, which gives 65,536 image tokens at $4096^2$ resolution.
Captions are encoded by the frozen text encoder of FLUX.2 Klein 4B~\cite{flux2klein}, and the text tokens perform joint self-attention with the image tokens.
We use 10,000 images from Aesthetic-Train-V2~\cite{zhang2025ultra}, center-cropped to $4096^2$, with their original captions, of which 9,500 are used for training and 500 are held out as the test set for evaluation.

\paragraph{Training.}
Both methods use the default DiT training setup, minimizing the squared-error velocity prediction loss, with the inputs and target velocity of C2S given by Eq.~(13).
For both methods, we sample timesteps from a logit-normal distribution, use a condition dropout of 0.1, and use the same images, timesteps, and noise at every training step.
We use the $\mu$P parameterization~\cite{yang2021tuning}, which Zheng \etal~\cite{zheng2025scaling} show to apply to diffusion transformers, with a base width of 256 and a single base learning rate of $7\times10^{-4}$ for all model sizes and both methods.
We train for up to 30 epochs using AdamW with a warmup-stable-decay learning rate schedule~\cite{hu2024minicpm,hagele2024scaling} with 500 warm-up steps and a decay to zero, no weight decay, and an effective batch size of 16 on 8 NVIDIA B200 GPUs.
Training FLOPs count the forward and backward passes of the transformer, with attention counted only over the token pairs that are computed.

\paragraph{Evaluation.}
As the training losses of the two methods are on different resolution scales, the test loss for both is the continuous-time negative ELBO~\cite{kingma2021variational} of the full-resolution latent, evaluated on held-out images.
Each C2S model is evaluated under its own coarse and sparse schedules, and each Full-Dense model at full resolution with dense attention.
At a lower-resolution step of C2S, the frequencies above the Nyquist limit contain no signal yet and thus add nothing to the loss.
For both methods, every frequency is evaluated from the same highest to the same lowest noise level, using 24 fixed quadrature timesteps and the same per-image noise, of which the lower-resolution steps of C2S take the low-frequency part.
Following Kaplan \etal~\cite{kaplan2020scaling} and Henighan \etal~\cite{henighan2020scaling}, Figure~8 shows, for each method, the runs on the compute-efficient frontier, \ie, the runs that reach the lowest test loss for a given amount of training FLOPs among all model sizes and training lengths.
We fit $L(C)=L_\infty+a\,C^{-b}$ to the compute-loss frontier of each method, where $L$ is the test loss and $C$ the training FLOPs, with a shared irreducible loss $L_\infty$ and method-specific $a$ and $b$.

\clearpage
\section{Extended Results and Ablations}
\label{sec:supp_results}

\subsection{Extended Attention Localization Analysis in Diffusion Models (Figure~2)}
\label{sec:supp_results_attention_localization}
\begin{figure}[!h]
  \centering
  \includegraphics[width=\textwidth]{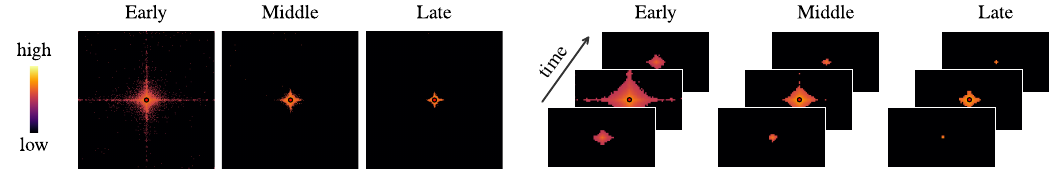}
  \caption{\textbf{Attention localization in diffusion models (averaged over 100 prompts).} For the token \protect\raisebox{0.15ex}{\setlength{\unitlength}{1pt}\begin{picture}(4,4)\put(2,2){\color{black}\circle*{4}}\put(2,2){\color{red}\circle*{2.5}}\end{picture}} at the center of the latent grid, we highlight the top 50\% of its attention mass, averaged over all heads and blocks, the denoising steps within each of the early, middle, and late denoising stages, and 100 prompts, with the color showing the attention weight within the highlighted region. \textbf{Left:} image generation with FLUX 3 Image Klein Base~\cite{flux3}. \textbf{Right:} video generation with WAN 2.2 A14B~\cite{wan22a14b}. Consistent with Figure~2, on average, attention becomes increasingly local in both space and time as denoising progresses.}
  \label{fig:supp_attention_localization}
\end{figure}

Figure~2 shows the attention localization behavior for one prompt in each of the image and video generation models.
Below, we analyze this behavior averaged over 100 prompts per model.
As in Figure~2, we use FLUX 3 Image Klein Base~\cite{flux3} for image generation at $4096^2$ and WAN 2.2 A14B~\cite{wan22a14b} for 5-second videos at 720p and 16~FPS, with Full-Dense inference at the default denoising steps (50 for FLUX 3 and 40 for WAN 2.2).
The prompts are drawn at random from the evaluation prompts used in Tables~1 and~2, respectively.
We pick the token at the center of the latent grid, and average its attention to the image or video tokens over all heads and blocks, the denoising steps within each of the early, middle, and late denoising stages, and the 100 prompts, and highlight the top 50\% of the averaged attention mass in Fig.~\ref{fig:supp_attention_localization}.
The early, middle, and late stages cover denoising steps 1--10, 21--30, and 41--50 of the 50 steps for FLUX 3, and steps 1--10, 16--25, and 31--40 of the 40 steps for WAN 2.2, respectively.
On average, attention becomes increasingly local as denoising progresses, in space for FLUX 3 and in both space and time for WAN 2.2, in agreement with Figure~2 and the corollary of Sec.~4.2.

\subsection{Extended \texorpdfstring{$\mathbf{4096^2}$}{4096x4096} Image Generation Results (Table~1)}
\label{sec:supp_results_image}
Due to space constraints, Table~1 reports only the wall-clock denoising speedup and the quality metrics of each method.
Table~\ref{tab:supp_latent_image_main} extends it with the number of denoising steps each baseline and ablation uses to match the runtime of C2S, the denoising FLOPs, and the wall-clock denoising time.
It also adds Full-Dense (step-reduced), which reduces the denoising steps of Full-Dense without changing resolution or attention.
On Ideogram~4, at the 4 denoising steps that DiTFastAttn needs to match the runtime of C2S, its calibration finds no layer whose attention can be compressed within the error threshold, so it uses dense attention in every layer, and its outputs and quality metrics are the same as those of Full-Dense (step-reduced).
Its FLOPs and denoising time are still higher, as it computes and caches the windowed-attention residual at every layer for possible reuse.
As in Table~1, C2S matches the quality of Full-Dense and outperforms the other acceleration methods at matched runtime on both Ideogram~4 and FLUX~3.
We defer the discussion of the C2S ablations to Sec.~\ref{sec:supp_results_ablations}.

\paragraph{Quantitative comparison without time matching.}
Table~\ref{tab:supp_latent_image_main} reduces the denoising steps of each baseline to match its runtime to that of C2S.
In Table~\ref{tab:supp_latent_image_flux3_50}, we instead keep every method at the default 50 denoising steps of FLUX~3 at $4096^2$, with the same prompts and metrics as Table~\ref{tab:supp_latent_image_main}.
Even against baselines that keep all 50 steps, C2S matches the quality of every acceleration baseline and of Full-Dense, while being $8.2\times$ faster than Full-Dense.
Taken together, Tables~\ref{tab:supp_latent_image_main} and~\ref{tab:supp_latent_image_flux3_50} show that C2S achieves the best speed-quality tradeoff among existing acceleration baselines.
The baselines match the quality of C2S only at 50 steps, and match its runtime only at 6 to 18 steps, where their quality drops.
Due to time and compute constraints, we report the comparison without time matching only on FLUX~3, whose denoising runtime is much lower than that of Ideogram~4, as shown in Table~\ref{tab:supp_latent_image_main}.
\begin{table}[!ht]
  \centering
  \caption{\textbf{Extended training-free image generation with Ideogram~4~\cite{ideogram-4-2026} and FLUX~3 Image Klein Base~\cite{flux3} (Extended Table~1).} We report the number of denoising steps used for each baseline to time-match C2S, denoising FLOPs, wall-clock denoising time, and speedup (Spd.) on denoising time. We report HPSv3 (HP3), HPSv2.1 (HP2.1), ImageReward (IR), PickScore (PS), CLIP-IQA$+$ (CQA+), MUSIQ (MSQ), VQAScore (VQA), and CLIP, with the \bestmark{best} and \secondmark{second-best} accelerated results highlighted. Methods are grouped as \resmark{resolution-only}, \attnmark{attention-only}, and \jointmark{joint}.}
  \label{tab:supp_latent_image_main}
  \small
  \setlength{\tabcolsep}{5pt}
  \resizebox{\textwidth}{!}{\begin{tabular}{c l c c c c c c c c c c c c}
    \toprule
    & \multirow{2}{*}{Method} & \multirow{2}{*}{Steps} & \multirow{2}{*}{TFLOPs$\downarrow$} & Time$\downarrow$ & Spd.$\uparrow$ & \multirow{2}{*}{HP3$\uparrow$} & \multirow{2}{*}{HP2.1$\uparrow$} & \multirow{2}{*}{IR$\uparrow$} & \multirow{2}{*}{PS$\uparrow$} & \multirow{2}{*}{CQA+$\uparrow$} & \multirow{2}{*}{MSQ$\uparrow$} & \multirow{2}{*}{VQA$\uparrow$} & \multirow{2}{*}{CLIP$\uparrow$} \\
    & & & & (s) & (time) & & & & & & & & \\
    \midrule
    \multicolumn{14}{c}{\textit{Ideogram~4 ($4096{\times}4096$)}} \\
    \midrule
    \rowcolor{refgray}
    & Full-Dense & 48 & 373{,}053 & 840.0 & 1.0$\times$ & 11.04 & 0.279 & 0.969 & 22.96 & 0.546 & 42.85 & 0.948 & 33.32 \\
    \hdashline\noalign{\vskip 2pt}
    & Full-Dense (step-reduced) & 4 & 31{,}088 & 70.2 & 12.0$\times$ & 1.54 & 0.192 & -0.241 & 20.88 & 0.442 & 25.06 & 0.865 & 30.92 \\
    \cellcolor{resgroup} & RALU~\cite{jeong2026training} & 7 & \second{29{,}906} & 73.2 & 11.5$\times$ & -4.45 & 0.144 & -1.313 & 19.43 & 0.453 & 24.67 & 0.679 & 27.40 \\
    \cellcolor{resgroup} & JiT~\cite{sun2026just} & 9 & 32{,}212 & 70.8 & 11.9$\times$ & 8.96 & 0.253 & 0.674 & 22.22 & 0.513 & 41.04 & 0.943 & 32.76 \\
    \cellcolor{resgroup} & SPEED~\cite{xiao2026spectral} & 17 & 35{,}704 & 81.1 & 10.4$\times$ & 10.74 & 0.278 & 0.942 & 22.61 & 0.580 & 44.08 & \best{0.947} & 32.29 \\
    \cellcolor{resgroup} & C2S (no attention) & 22 & \best{29{,}017} & 66.3 & \second{12.7$\times$} & \second{10.88} & \second{0.283} & \second{0.951} & \second{22.74} & 0.576 & 44.43 & \best{0.947} & 32.37 \\
    \cellcolor{attngroup} & DiTFastAttn~\cite{yuan2024ditfastattn} & 4 & 36{,}309 & 86.1 & 9.8$\times$ & 1.54 & 0.192 & -0.241 & 20.88 & 0.442 & 25.06 & 0.865 & 30.92 \\
    \cellcolor{attngroup} & AReA~\cite{rajabi2026area} & 7 & 32{,}773 & 72.4 & 11.6$\times$ & 10.18 & 0.274 & 0.894 & 22.67 & 0.550 & 43.54 & \second{0.945} & \second{32.82} \\
    \cellcolor{attngroup} & C2S (no resolution) & 5 & 31{,}351 & 69.6 & 12.1$\times$ & 6.46 & 0.234 & 0.436 & 21.76 & 0.444 & 31.70 & 0.915 & 32.20 \\
    \cellcolor{attngroup} & C2S (no schedule) & 11 & 33{,}447 & \second{66.2} & \second{12.7$\times$} & 6.59 & 0.217 & -0.749 & 20.35 & 0.583 & \second{44.78} & 0.877 & 29.04 \\
    \cellcolor{jointgroup} & C2S (coarse + fixed window) & 46 & 31{,}463 & 67.2 & 12.5$\times$ & 9.49 & 0.266 & 0.226 & 21.68 & \second{0.594} & 44.16 & 0.920 & 31.68 \\
    \cellcolor{jointgroup} & \textbf{C2S} & 48 & 31{,}351 & \best{65.6} & \best{12.8$\times$} & \best{11.08} & \best{0.286} & \best{0.960} & \best{22.76} & \best{0.602} & \best{45.68} & \best{0.947} & \best{32.92} \\
    \midrule
    \multicolumn{14}{c}{\textit{FLUX~3 ($4096{\times}4096$)}} \\
    \midrule
    \rowcolor{refgray}
    & Full-Dense & 50 & 211{,}142 & 156.1 & 1.0$\times$ & 11.51 & 0.305 & 1.364 & 23.02 & 0.579 & 42.57 & 0.959 & 34.68 \\
    \hdashline\noalign{\vskip 2pt}
    & Full-Dense (step-reduced) & 7 & 29{,}560 & 21.8 & 7.2$\times$ & 9.14 & 0.280 & 1.219 & 22.49 & 0.490 & 35.43 & 0.957 & 34.38 \\
    \cellcolor{resgroup} & RALU~\cite{jeong2026training} & 12 & 27{,}296 & 20.8 & 7.5$\times$ & 9.47 & 0.286 & 1.295 & 22.55 & 0.512 & 38.56 & \second{0.958} & 34.53 \\
    \cellcolor{resgroup} & JiT~\cite{sun2026just} & 18 & 25{,}973 & \second{19.6} & \second{8.0$\times$} & 9.13 & 0.281 & 1.175 & 22.32 & 0.523 & 37.52 & 0.954 & 34.49 \\
    \cellcolor{resgroup} & SPEED~\cite{xiao2026spectral} & 17 & 27{,}325 & 20.3 & 7.7$\times$ & 10.73 & 0.299 & 1.347 & 22.80 & 0.613 & 41.78 & \best{0.959} & 34.71 \\
    \cellcolor{resgroup} & C2S (no attention) & 24 & 27{,}532 & 20.6 & 7.6$\times$ & \second{11.17} & \second{0.304} & \second{1.376} & 22.81 & \second{0.642} & \second{41.98} & \best{0.959} & \second{34.72} \\
    \cellcolor{attngroup} & DiTFastAttn~\cite{yuan2024ditfastattn} & 6 & 29{,}173 & 22.4 & 7.0$\times$ & 8.53 & 0.273 & 1.158 & 22.35 & 0.478 & 33.64 & 0.956 & 34.30 \\
    \cellcolor{attngroup} & AReA~\cite{rajabi2026area} & 10 & 25{,}883 & 19.7 & 7.9$\times$ & 9.50 & 0.280 & 1.226 & 22.61 & 0.553 & 37.79 & \second{0.958} & 34.47 \\
    \cellcolor{attngroup} & C2S (no resolution) & 9 & 28{,}649 & 21.7 & 7.2$\times$ & 9.99 & 0.289 & 1.279 & 22.74 & 0.509 & 37.38 & \second{0.958} & 34.44 \\
    \cellcolor{attngroup} & C2S (no schedule) & 17 & 23{,}687 & 19.8 & 7.9$\times$ & 8.05 & 0.261 & 0.240 & 21.28 & 0.560 & 37.15 & 0.910 & 32.32 \\
    \cellcolor{jointgroup} & C2S (coarse + fixed window) & 50 & \second{22{,}728} & 20.2 & 7.7$\times$ & 11.16 & 0.300 & 1.315 & \second{22.91} & 0.640 & 41.24 & \second{0.958} & 34.70 \\
    \cellcolor{jointgroup} & \textbf{C2S} & 50 & \best{22{,}432} & \best{19.0} & \best{8.2$\times$} & \best{11.55} & \best{0.307} & \best{1.394} & \best{22.98} & \best{0.654} & \best{42.21} & \best{0.959} & \best{34.80} \\
    \bottomrule
  \end{tabular}}
\end{table}
 \begin{table}[!ht]
  \centering
  \caption{\textbf{Training-free image generation with FLUX~3 Image Klein Base~\cite{flux3} at $4096^2$ without time matching.} Every method uses 50 denoising steps. We report the number of denoising steps, denoising FLOPs, wall-clock denoising time, and speedup (Spd.) on denoising time. We report HPSv3 (HP3), HPSv2.1 (HP2.1), ImageReward (IR), PickScore (PS), CLIP-IQA$+$ (CQA+), MUSIQ (MSQ), VQAScore (VQA), and CLIP, with the \bestmark{best} and \secondmark{second-best} accelerated results highlighted. Methods are grouped as \resmark{resolution-only}, \attnmark{attention-only}, and \jointmark{joint}.}
  \label{tab:supp_latent_image_flux3_50}
  \small
  \setlength{\tabcolsep}{5pt}
  \resizebox{\textwidth}{!}{\begin{tabular}{c l c c c c c c c c c c c c}
    \toprule
    & \multirow{2}{*}{Method} & \multirow{2}{*}{Steps} & \multirow{2}{*}{TFLOPs$\downarrow$} & Time$\downarrow$ & Spd.$\uparrow$ & \multirow{2}{*}{HP3$\uparrow$} & \multirow{2}{*}{HP2.1$\uparrow$} & \multirow{2}{*}{IR$\uparrow$} & \multirow{2}{*}{PS$\uparrow$} & \multirow{2}{*}{CQA+$\uparrow$} & \multirow{2}{*}{MSQ$\uparrow$} & \multirow{2}{*}{VQA$\uparrow$} & \multirow{2}{*}{CLIP$\uparrow$} \\
    & & & & (s) & (time) & & & & & & & & \\
    \midrule
    \rowcolor{refgray}
    & Full-Dense & 50 & 211{,}142 & 156.1 & 1.0$\times$ & 11.51 & 0.305 & 1.364 & 23.02 & 0.579 & 42.57 & 0.959 & 34.68 \\
    \hdashline\noalign{\vskip 2pt}
    \cellcolor{resgroup} & RALU~\cite{jeong2026training} & 50 & 107{,}078 & 82.5 & 1.9$\times$ & 11.29 & \second{0.305} & 1.341 & 22.94 & 0.599 & 42.10 & \second{0.959} & 34.72 \\
    \cellcolor{resgroup} & JiT~\cite{sun2026just} & 50 & 79{,}656 & 61.5 & 2.5$\times$ & 10.12 & 0.292 & 1.265 & 22.56 & 0.555 & 40.92 & 0.955 & 34.60 \\
    \cellcolor{resgroup} & SPEED~\cite{xiao2026spectral} & 50 & 81{,}901 & 62.3 & 2.5$\times$ & 11.51 & \second{0.305} & \second{1.388} & 22.99 & 0.653 & \second{42.53} & \best{0.960} & \second{34.78} \\
    \cellcolor{resgroup} & C2S (no attention) & 50 & 59{,}825 & 45.9 & 3.4$\times$ & \second{11.54} & \best{0.307} & 1.387 & 22.92 & \best{0.655} & 42.49 & \second{0.959} & \best{34.80} \\
    \cellcolor{attngroup} & DiTFastAttn~\cite{yuan2024ditfastattn} & 50 & 124{,}111 & 102.6 & 1.5$\times$ & 11.01 & 0.298 & 1.326 & 22.62 & 0.589 & \best{42.80} & 0.958 & 34.62 \\
    \cellcolor{attngroup} & AReA~\cite{rajabi2026area} & 50 & 140{,}311 & 130.8 & 1.2$\times$ & 11.24 & 0.296 & 1.327 & \second{23.02} & 0.640 & 42.20 & 0.958 & 34.70 \\
    \cellcolor{attngroup} & C2S (no resolution) & 50 & 152{,}065 & 119.0 & 1.3$\times$ & \second{11.54} & \second{0.305} & 1.366 & \best{23.08} & 0.567 & 41.71 & \second{0.959} & 34.66 \\
    \cellcolor{attngroup} & C2S (no schedule) & 50 & 69{,}677 & 60.0 & 2.6$\times$ & 8.04 & 0.264 & 0.259 & 21.34 & 0.586 & 37.64 & 0.909 & 32.39 \\
    \cellcolor{jointgroup} & C2S (coarse + fixed window) & 50 & \second{22{,}728} & \second{20.2} & \second{7.7$\times$} & 11.16 & 0.300 & 1.315 & 22.91 & 0.640 & 41.24 & 0.958 & 34.70 \\
    \cellcolor{jointgroup} & \textbf{C2S} & 50 & \best{22{,}432} & \best{19.0} & \best{8.2$\times$} & \best{11.55} & \best{0.307} & \best{1.394} & 22.98 & \second{0.654} & 42.21 & \second{0.959} & \best{34.80} \\
    \bottomrule
  \end{tabular}}
\end{table}
 
\newpage \subsection{\texorpdfstring{$\mathbf{2048^2}$}{2048x2048} Image Generation Results}
\label{sec:supp_results_2k}
Table~\ref{tab:supp_latent_image_2k} reports results on Ideogram~4 at $2048^2$ resolution, where we run C2S with 48, 24, and 12 denoising steps to compare the efficiency-quality tradeoff at three runtime budgets, and run the baselines from Table~1 and Table~\ref{tab:supp_latent_image_main} with their denoising steps reduced to match the runtime of C2S.
We omit AReA~\cite{rajabi2026area}, as its official configuration applies no acceleration at this resolution.
C2S remains effective at this lower resolution, outperforming all other acceleration methods on most metrics at every runtime budget.
The advantage grows as the budget shrinks, with C2S achieving up to a $10\times$ speedup while still maintaining high generation quality.
Fig.~\ref{fig:supp_qual_ideogram_2k} shows the corresponding qualitative comparisons, which we discuss in Sec.~\ref{sec:supp_results_qualitative}.
We defer the discussion of the C2S ablations to Sec.~\ref{sec:supp_results_ablations}.
Comparing across resolutions, C2S generates a $4096^2$ image in 65.6 seconds (Table~\ref{tab:supp_latent_image_main}), which is $1.4\times$ faster than the 94.6 seconds that Full-Dense takes to generate a $2048^2$ image (Table~\ref{tab:supp_latent_image_2k}), even though the $4096^2$ image has $4\times$ more tokens and $16\times$ the self-attention cost.
\begin{table}[!t]
  \centering
  \caption{\textbf{Training-free image generation with Ideogram~4~\cite{ideogram-4-2026} at $2048^2$.} We run C2S with 48, 24, and 12 denoising steps, and for each we report the number of denoising steps used for each baseline to time-match C2S, denoising FLOPs, wall-clock denoising time, and speedup (Spd.) on denoising time. We report HPSv3 (HP3), HPSv2.1 (HP2.1), ImageReward (IR), PickScore (PS), CLIP-IQA$+$ (CQA+), MUSIQ (MSQ), VQAScore (VQA), and CLIP, with the \bestmark{best} and \secondmark{second-best} accelerated results highlighted within each group. Methods are grouped as \resmark{resolution-only}, \attnmark{attention-only}, and \jointmark{joint}.}
  \label{tab:supp_latent_image_2k}
  \small
  \setlength{\tabcolsep}{5pt}
  \resizebox{\textwidth}{!}{\begin{tabular}{c l c c c c c c c c c c c c}
    \toprule
    & \multirow{2}{*}{Method} & \multirow{2}{*}{Steps} & \multirow{2}{*}{TFLOPs$\downarrow$} & Time$\downarrow$ & Spd.$\uparrow$ & \multirow{2}{*}{HP3$\uparrow$} & \multirow{2}{*}{HP2.1$\uparrow$} & \multirow{2}{*}{IR$\uparrow$} & \multirow{2}{*}{PS$\uparrow$} & \multirow{2}{*}{CQA+$\uparrow$} & \multirow{2}{*}{MSQ$\uparrow$} & \multirow{2}{*}{VQA$\uparrow$} & \multirow{2}{*}{CLIP$\uparrow$} \\
    & & & & (s) & (time) & & & & & & & & \\
    \midrule
    \rowcolor{refgray}
    & Full-Dense     & 48 & 45{,}165 & 94.6 & 1.0$\times$ & 11.60 & 0.287 & 0.972 & 23.09 & 0.619 & 60.80 & 0.950 & 32.96 \\
    \midrule
    \multicolumn{14}{c}{\textit{C2S with 48 denoising steps}} \\
    \midrule
    & Full-Dense (step-reduced) & 20 & 18{,}819 & 39.3 & \best{2.4$\times$} & 11.20 & \best{0.285} & 0.934 & 22.91 & 0.611 & 60.47 & \second{0.950} & 32.89 \\
    \cellcolor{resgroup} & RALU~\cite{jeong2026training} & 33 & 17{,}895 & \second{39.1} & \best{2.4$\times$} & 11.15 & 0.283 & 0.938 & \second{22.94} & 0.625 & 61.65 & 0.948 & 32.98 \\
    \cellcolor{resgroup} & JiT~\cite{sun2026just} & 30 & 18{,}875 & 40.1 & \best{2.4$\times$} & 10.74 & 0.274 & 0.879 & 22.85 & 0.597 & 59.41 & \best{0.951} & 32.86 \\
    \cellcolor{resgroup} & SPEED~\cite{xiao2026spectral} & 30 & 18{,}302 & 39.4 & \best{2.4$\times$} & 11.17 & \second{0.284} & 0.930 & 22.92 & \second{0.640} & 62.40 & \best{0.951} & 32.88 \\
    \cellcolor{resgroup} & C2S (no attention) & 36 & \best{17{,}474} & \second{39.1} & \best{2.4$\times$} & 11.18 & \best{0.285} & 0.937 & 22.86 & 0.639 & \second{62.73} & \best{0.951} & 32.95 \\
    \cellcolor{attngroup} & DiTFastAttn~\cite{yuan2024ditfastattn} & 20 & 18{,}578 & 41.4 & \second{2.3$\times$} & \second{11.23} & 0.282 & 0.931 & 22.86 & 0.613 & 59.46 & \second{0.950} & \second{33.02} \\
    \cellcolor{attngroup} & C2S (no resolution) & 25 & 19{,}616 & 40.4 & \second{2.3$\times$} & 11.17 & \second{0.284} & \second{0.940} & \best{23.04} & 0.614 & 60.42 & \second{0.950} & 32.71 \\
    \cellcolor{attngroup} & C2S (no schedule) & 26 & 19{,}544 & 40.2 & \best{2.4$\times$} & 10.11 & 0.262 & 0.334 & 22.04 & 0.632 & 61.10 & 0.920 & 31.52 \\
    \cellcolor{jointgroup} & C2S (coarse + fixed window) & 46 & 17{,}850 & 39.6 & \best{2.4$\times$} & 11.21 & \best{0.285} & 0.936 & 22.87 & \second{0.640} & 60.22 & \best{0.951} & \best{33.05} \\
    \cellcolor{jointgroup} & \textbf{C2S} & 48 & \second{17{,}818} & \best{39.0} & \best{2.4$\times$} & \best{11.25} & \best{0.285} & \best{0.948} & 22.88 & \best{0.654} & \best{63.46} & \best{0.951} & \second{33.02} \\
    \midrule
    \multicolumn{14}{c}{\textit{C2S with 24 denoising steps}} \\
    \midrule
    & Full-Dense (step-reduced) & 10 & 9{,}409 & 19.7 & \second{4.8$\times$} & 10.63 & 0.275 & 0.868 & 22.76 & 0.590 & 58.69 & 0.946 & 32.72 \\
    \cellcolor{resgroup} & RALU~\cite{jeong2026training} & 17 & \second{8{,}751} & 19.5 & \second{4.8$\times$} & 11.12 & 0.283 & 0.910 & \best{22.88} & 0.621 & 61.67 & 0.948 & 32.98 \\
    \cellcolor{resgroup} & JiT~\cite{sun2026just} & 15 & 9{,}221 & 19.7 & \second{4.8$\times$} & 10.55 & 0.271 & 0.842 & 22.77 & 0.594 & 59.43 & \second{0.950} & 32.82 \\
    \cellcolor{resgroup} & SPEED~\cite{xiao2026spectral} & 15 & 9{,}151 & 19.7 & \second{4.8$\times$} & 11.16 & 0.283 & 0.926 & \best{22.88} & 0.637 & 62.29 & 0.949 & 32.89 \\
    \cellcolor{resgroup} & C2S (no attention) & 18 & \best{8{,}522} & \best{19.2} & \best{4.9$\times$} & \best{11.22} & \second{0.284} & \second{0.934} & 22.83 & \second{0.638} & \second{62.69} & \best{0.951} & \best{33.02} \\
    \cellcolor{attngroup} & DiTFastAttn~\cite{yuan2024ditfastattn} & 9 & 9{,}165 & 23.5 & 4.0$\times$ & 10.15 & 0.269 & 0.814 & 22.62 & 0.581 & 57.09 & 0.945 & 32.73 \\
    \cellcolor{attngroup} & C2S (no resolution) & 12 & 9{,}469 & \second{19.4} & \best{4.9$\times$} & 10.97 & 0.279 & 0.900 & \second{22.87} & 0.597 & 59.58 & 0.949 & 32.66 \\
    \cellcolor{attngroup} & C2S (no schedule) & 13 & 9{,}772 & 20.1 & 4.7$\times$ & 9.68 & 0.255 & 0.291 & 21.89 & 0.618 & 60.24 & 0.919 & 31.50 \\
    \cellcolor{jointgroup} & C2S (coarse + fixed window) & 23 & 8{,}756 & 19.6 & \second{4.8$\times$} & 11.01 & 0.275 & 0.927 & 22.85 & 0.626 & 59.11 & \second{0.950} & 32.07 \\
    \cellcolor{jointgroup} & \textbf{C2S} & 24 & 8{,}759 & \best{19.2} & \best{4.9$\times$} & \second{11.21} & \best{0.285} & \best{0.949} & 22.86 & \best{0.647} & \best{63.20} & \best{0.951} & \second{33.01} \\
    \midrule
    \multicolumn{14}{c}{\textit{C2S with 12 denoising steps}} \\
    \midrule
    & Full-Dense (step-reduced) & 5 & 4{,}705 & 9.9 & 9.5$\times$ & 5.29 & 0.220 & 0.111 & 21.46 & 0.511 & 47.23 & 0.893 & 31.33 \\
    \cellcolor{resgroup} & RALU~\cite{jeong2026training} & 8 & 4{,}286 & 10.0 & 9.5$\times$ & 8.45 & 0.257 & 0.682 & 21.84 & 0.560 & 55.83 & 0.921 & 32.63 \\
    \cellcolor{resgroup} & JiT~\cite{sun2026just} & 8 & 4{,}864 & 10.5 & 9.0$\times$ & 9.91 & 0.266 & 0.819 & 22.53 & 0.572 & 58.02 & 0.916 & 32.76 \\
    \cellcolor{resgroup} & SPEED~\cite{xiao2026spectral} & 9 & 5{,}160 & 11.3 & 8.4$\times$ & 10.78 & \best{0.283} & 0.928 & 22.76 & 0.601 & 58.86 & \second{0.949} & 32.16 \\
    \cellcolor{resgroup} & C2S (no attention) & 10 & 4{,}595 & 10.4 & 9.1$\times$ & 10.84 & \second{0.281} & \second{0.935} & 22.76 & \second{0.615} & 60.46 & \best{0.951} & \best{33.16} \\
    \cellcolor{attngroup} & DiTFastAttn~\cite{yuan2024ditfastattn} & 4 & \best{4{,}124} & \second{9.8} & \second{9.6$\times$} & 0.27 & 0.178 & -0.641 & 20.44 & 0.479 & 40.75 & 0.795 & 29.41 \\
    \cellcolor{attngroup} & C2S (no resolution) & 6 & 4{,}781 & 9.9 & 9.5$\times$ & 7.97 & 0.243 & 0.476 & 22.04 & 0.538 & 53.15 & 0.926 & 32.18 \\
    \cellcolor{attngroup} & C2S (no schedule) & 7 & 5{,}262 & 10.9 & 8.6$\times$ & 8.13 & 0.236 & 0.093 & 21.47 & 0.579 & 56.71 & 0.915 & 31.28 \\
    \cellcolor{jointgroup} & C2S (coarse + fixed window) & 12 & 4{,}406 & 10.0 & 9.5$\times$ & \second{10.85} & 0.264 & 0.901 & \second{22.77} & 0.608 & \second{60.85} & \best{0.951} & 32.10 \\
    \cellcolor{jointgroup} & \textbf{C2S} & 12 & \second{4{,}251} & \best{9.5} & \best{10.0$\times$} & \best{11.03} & \best{0.283} & \best{0.943} & \best{22.78} & \best{0.638} & \best{62.91} & \best{0.951} & \second{33.06} \\
    \bottomrule
  \end{tabular}}
\end{table}
 
\subsection{Extended Video Generation Results (Table~2)}
\label{sec:supp_results_video}
Due to space constraints, Table~2 reports only the wall-clock denoising speedup and the VBench metrics of each method.
Table~\ref{tab:supp_latent_video_a14b} extends it with the number of denoising steps each baseline and ablation uses to match the runtime of C2S, the denoising FLOPs, and the wall-clock denoising time.
It also adds Full-Dense (step-reduced), which reduces the denoising steps of Full-Dense without changing resolution or attention.
Jenga and SVG2 have the lowest FLOPs in Table~\ref{tab:supp_latent_video_a14b}, but their kernels do not turn this FLOP reduction directly into wall-clock speedups, so they still need to reduce their denoising steps to match the runtime of C2S.
As in Table~2, C2S preserves the generation quality of Full-Dense and reaches the highest VBench quality score, aesthetic quality, imaging quality, and subject consistency among acceleration methods at both 720p and 960p.
Figs.~\ref{fig:supp_qual_video_720p} and~\ref{fig:supp_qual_video_960p} show the corresponding qualitative comparisons, which we discuss in Sec.~\ref{sec:supp_results_qualitative}.
We defer the discussion of the C2S ablations to Sec.~\ref{sec:supp_results_ablations}.
\begin{table}[!ht]
  \centering
  \caption{\textbf{Extended training-free video generation with WAN~2.2 A14B~\cite{wan22a14b} at 720p and 960p (Extended Table~2).} We report the number of denoising steps used for each baseline to time-match C2S, denoising FLOPs, wall-clock denoising time, and speedup (Spd.) on denoising time. We report VBench quality score (Qual.)~\cite{huang2024vbench}, aesthetic quality (AQ), imaging quality (IQ), subject consistency (SC), background consistency (BC), temporal flickering (FL), motion smoothness (MS), and dynamic degree (DD), with the \bestmark{best} and \secondmark{second-best} accelerated results highlighted. Methods are grouped as \resmark{resolution-only}, \attnmark{attention-only}, and \jointmark{joint}.}
  \label{tab:supp_latent_video_a14b}
  \small
  \setlength{\tabcolsep}{5pt}
  \resizebox{\textwidth}{!}{\begin{tabular}{c l c c c c c c c c c c c c}
    \toprule
    & \multirow{2}{*}{Method} & \multirow{2}{*}{Steps} & \multirow{2}{*}{PFLOPs$\downarrow$} & Time$\downarrow$ & Spd.$\uparrow$ & \multirow{2}{*}{Qual.$\uparrow$} & \multirow{2}{*}{AQ$\uparrow$} & \multirow{2}{*}{IQ$\uparrow$} & \multirow{2}{*}{SC$\uparrow$} & \multirow{2}{*}{BC$\uparrow$} & \multirow{2}{*}{FL$\uparrow$} & \multirow{2}{*}{MS$\uparrow$} & \multirow{2}{*}{DD$\uparrow$} \\
    & & & & (s) & (time) & & & & & & & & \\
    \midrule
    \multicolumn{14}{c}{\textit{720p ($81{\times}720{\times}1280$)}} \\
    \midrule
    \rowcolor{refgray}
    & Full-Dense & 40 & 524.1 & 1150.0 & 1.0$\times$ & 0.8269 & 0.6258 & 0.6939 & 0.9384 & 0.9534 & 0.9660 & 0.9828 & 0.6650 \\
    \hdashline\noalign{\vskip 2pt}
    & Full-Dense (step-reduced) & 11 & 144.1 & 316.2 & 3.6$\times$ & 0.8140 & 0.6160 & 0.6488 & 0.9319 & 0.9507 & 0.9671 & 0.9804 & 0.6400 \\
    \cellcolor{resgroup} & SPEED~\cite{xiao2026spectral} & 21 & 139.1 & 302.8 & \second{3.8$\times$} & 0.8196 & 0.6219 & 0.6714 & 0.9341 & 0.9534 & 0.9669 & 0.9810 & 0.6400 \\
    \cellcolor{resgroup} & C2S (no attention) & 24 & 135.2 & 295.6 & \best{3.9$\times$} & \second{0.8227} & 0.6243 & 0.6743 & \second{0.9356} & \second{0.9546} & \best{0.9725} & 0.9808 & 0.6350 \\
    \cellcolor{attngroup} & SVG2~\cite{yang2026sparse} & 12 & \second{98.0} & 299.3 & \second{3.8$\times$} & 0.8164 & 0.6200 & 0.6541 & 0.9322 & 0.9501 & 0.9667 & 0.9806 & 0.6550 \\
    \cellcolor{attngroup} & RadialAttention~\cite{li2026radial} & 14 & 122.1 & 295.3 & \best{3.9$\times$} & 0.8168 & 0.6192 & 0.6596 & 0.9311 & 0.9485 & 0.9662 & 0.9806 & 0.6600 \\
    \cellcolor{attngroup} & C2S (no resolution) & 13 & 133.0 & 294.4 & \best{3.9$\times$} & 0.8177 & 0.6195 & 0.6665 & 0.9283 & 0.9470 & 0.9653 & 0.9803 & \second{0.6750} \\
    \cellcolor{attngroup} & C2S (no schedule) & 18 & 130.5 & 306.4 & \second{3.8$\times$} & 0.8089 & 0.6205 & \second{0.6774} & 0.8844 & 0.9255 & 0.9669 & \second{0.9823} & \second{0.6750} \\
    \cellcolor{jointgroup} & Jenga~\cite{zhang2025trainingfree} & 21 & \best{78.1} & \second{292.1} & \best{3.9$\times$} & 0.8193 & 0.6232 & 0.6653 & 0.9271 & 0.9544 & 0.9646 & 0.9798 & \best{0.6800} \\
    \cellcolor{jointgroup} & C2S (coarse + fixed window) & 36 & 125.3 & 301.1 & \second{3.8$\times$} & 0.8036 & \second{0.6244} & 0.6740 & 0.8856 & 0.9249 & 0.9707 & 0.9756 & 0.6300 \\
    \cellcolor{jointgroup} & \textbf{C2S} & 40 & 128.1 & \best{291.8} & \best{3.9$\times$} & \best{0.8285} & \best{0.6300} & \best{0.6865} & \best{0.9363} & \best{0.9552} & \second{0.9709} & \best{0.9844} & 0.6550 \\
    \midrule
    \multicolumn{14}{c}{\textit{960p ($81{\times}960{\times}1664$)}} \\
    \midrule
    \rowcolor{refgray}
    & Full-Dense & 40 & 1384.4 & 3074.2 & 1.0$\times$ & 0.8237 & 0.6376 & 0.6896 & 0.9401 & 0.9534 & 0.9677 & 0.9836 & 0.5900 \\
    \hdashline\noalign{\vskip 2pt}
    & Full-Dense (step-reduced) & 6 & 207.7 & 461.3 & 6.7$\times$ & 0.7943 & 0.6033 & 0.5639 & 0.9286 & 0.9503 & 0.9631 & 0.9819 & 0.6000 \\
    \cellcolor{resgroup} & SPEED~\cite{xiao2026spectral} & 15 & 206.9 & 456.8 & 6.7$\times$ & 0.8140 & 0.6411 & 0.6498 & 0.9324 & 0.9504 & 0.9661 & 0.9794 & 0.6000 \\
    \cellcolor{resgroup} & C2S (no attention) & 18 & 184.2 & \second{407.3} & \best{7.6$\times$} & \second{0.8210} & \second{0.6434} & 0.6579 & \second{0.9331} & 0.9515 & \best{0.9715} & \second{0.9826} & 0.6150 \\
    \cellcolor{attngroup} & SVG2~\cite{yang2026sparse} & 7 & \second{134.6} & 447.8 & 6.9$\times$ & 0.8053 & 0.6127 & 0.5978 & 0.9273 & 0.9494 & \second{0.9708} & 0.9811 & 0.6250 \\
    \cellcolor{attngroup} & RadialAttention~\cite{li2026radial} & 8 & 172.2 & 444.8 & 6.9$\times$ & 0.8091 & 0.6173 & 0.6183 & 0.9261 & 0.9498 & 0.9683 & 0.9804 & 0.6450 \\
    \cellcolor{attngroup} & C2S (no resolution) & 8 & 212.3 & 454.5 & 6.8$\times$ & 0.8110 & 0.6188 & 0.6298 & 0.9301 & 0.9514 & 0.9692 & 0.9811 & 0.6200 \\
    \cellcolor{attngroup} & C2S (no schedule) & 12 & 207.1 & 430.5 & 7.1$\times$ & 0.8063 & 0.6264 & 0.6689 & 0.8843 & 0.9247 & 0.9672 & 0.9820 & \second{0.6500} \\
    \cellcolor{jointgroup} & Jenga~\cite{zhang2025trainingfree} & 12 & \best{94.8} & 421.9 & 7.3$\times$ & 0.8120 & 0.6433 & 0.6327 & 0.9225 & \best{0.9527} & 0.9627 & 0.9770 & \best{0.6550} \\
    \cellcolor{jointgroup} & C2S (coarse + fixed window) & 33 & 188.1 & 414.2 & \second{7.4$\times$} & 0.8091 & 0.6417 & \second{0.6838} & 0.8835 & 0.9225 & 0.9699 & \second{0.9826} & 0.6150 \\
    \cellcolor{jointgroup} & \textbf{C2S} & 40 & 181.7 & \best{404.6} & \best{7.6$\times$} & \best{0.8288} & \best{0.6508} & \best{0.6884} & \best{0.9347} & \second{0.9519} & 0.9705 & \best{0.9835} & 0.6350 \\
    \bottomrule
  \end{tabular}}
\end{table}
 
\subsection{Additional Results of C2S with Distillation (Table~3)}
\label{sec:supp_results_distillation}
Table~3 shows that C2S is compatible with the distilled FLUX~3 Image Klein and WAN~2.2 A14B models without additional training.
Table~\ref{tab:supp_compatibility_distillation} and Table~\ref{tab:supp_compatibility_distillation_video} repeat these results and add FLUX.2 Klein~\cite{flux2klein} at $2048^2$ resolution, a second distilled image model at a lower resolution.
On FLUX.2 Klein, C2S raises the total denoising speedup over the base model from $24.2\times$ to $83.9\times$, which corresponds to $0.60$ effective base-model steps.
Across all three models, C2S maintains the generation quality of the distilled model, and on FLUX.2 Klein and WAN~2.2 it improves most of the quality metrics.
We hypothesize that early denoising at lower resolutions helps the few-step distilled models establish global composition, while local attention later in denoising benefits sharp details.
Even though the distilled models still run 4 to 16 denoising steps, C2S generates in less time than a single base-model denoising step on all three of them.
Fig.~\ref{fig:supp_qual_distillation} shows the corresponding qualitative comparisons, which we discuss in Sec.~\ref{sec:supp_results_qualitative}.
\begin{table}[!t]
  \centering
  \caption{\textbf{Compatibility of C2S with distillation on FLUX~3 Image Klein~\cite{flux3} and FLUX.2 Klein~\cite{flux2klein}.}
    C2S uses the same checkpoint, step count, and denoising schedule as each distilled model.
    Effective steps (Eff. steps) equal the base step count of 50 divided by the speedup (Spd.).
    Metrics and highlighting follow Table~1.
    On both models, C2S generates high-quality images in less time than a single base-model denoising step.}
  \label{tab:supp_compatibility_distillation}
  \small
  \setlength{\tabcolsep}{5pt}
  \resizebox{\textwidth}{!}{\begin{tabular}{l ccccccccccccc}
    \toprule
    Method & Steps & TFLOPs$\downarrow$ & Time (s)$\downarrow$ & Spd.$\uparrow$ & Eff. steps$\downarrow$ & HP3$\uparrow$ & HP2.1$\uparrow$ & IR$\uparrow$ & PS$\uparrow$ & CQA+$\uparrow$ & MSQ$\uparrow$ & VQA$\uparrow$ & CLIP$\uparrow$ \\
    \midrule
    \multicolumn{14}{c}{\textit{FLUX~3 Image Klein ($4096{\times}4096$)}} \\
    \midrule
    \rowcolor{refgray}
    Base & 50 & 211{,}142 & 156.1 & 1.0$\times$ & 50.00 & 11.51 & 0.305 & 1.364 & 23.02 & 0.579 & 42.57 & 0.959 & 34.68 \\
    \hdashline\noalign{\vskip 2pt}
    Distilled & 16 & \second{36{,}657} & \second{27.0} & \second{5.8$\times$} & \second{8.62} & \best{12.11} & \best{0.310} & \second{1.390} & \best{23.29} & \second{0.553} & \best{41.54} & \best{0.957} & \second{34.20} \\
    + \textbf{C2S} & 16 & \best{2{,}065} & \best{1.8} & \best{86.6$\times$} & \best{0.58} & \second{11.91} & \second{0.309} & \best{1.398} & \second{23.15} & \best{0.648} & \second{40.84} & \second{0.956} & \best{34.35} \\
    \midrule
    \multicolumn{14}{c}{\textit{FLUX.2 Klein ($2048{\times}2048$)}} \\
    \midrule
    \rowcolor{refgray}
    Base & 50 & 38{,}560 & 78.2 & 1.0$\times$ & 50.00 & 10.55 & 0.283 & 1.131 & 22.45 & 0.591 & 54.78 & 0.952 & 34.17 \\
    \hdashline\noalign{\vskip 2pt}
    Distilled & 4 & \second{1{,}542} & \second{3.2} & \second{24.2$\times$} & \second{2.07} & \best{12.36} & \second{0.310} & \second{1.375} & \second{23.38} & \second{0.639} & \second{60.75} & \second{0.956} & \second{34.45} \\
    + \textbf{C2S} & 4 & \best{419} & \best{0.9} & \best{83.9$\times$} & \best{0.60} & \second{12.06} & \best{0.315} & \best{1.427} & \best{23.39} & \best{0.669} & \best{64.08} & \best{0.957} & \best{34.74} \\
    \bottomrule
  \end{tabular}}

  \vspace{1.5em}

    \caption{\textbf{Compatibility of C2S with distillation on WAN~2.2 A14B~\cite{wan22a14b}.}
    C2S uses the same checkpoint, step count, and denoising schedule as the distilled WAN2.2-Lightning V2.0 model~\cite{wan22lightning}.
    Effective steps (Eff. steps) equal the base step count of 40 divided by the speedup (Spd.).
    Metrics and highlighting follow Table~2.
    C2S generates high-quality videos in less time than a single base-model denoising step.}
  \label{tab:supp_compatibility_distillation_video}
  \small
  \setlength{\tabcolsep}{5pt}
  \resizebox{\textwidth}{!}{\begin{tabular}{l ccccccccccccc}
    \toprule
    Method & Steps & PFLOPs$\downarrow$ & Time (s)$\downarrow$ & Spd.$\uparrow$ & Eff. steps$\downarrow$ & Qual.$\uparrow$ & AQ$\uparrow$ & IQ$\uparrow$ & SC$\uparrow$ & BC$\uparrow$ & FL$\uparrow$ & MS$\uparrow$ & DD$\uparrow$ \\
    \midrule
    \multicolumn{14}{c}{\textit{WAN~2.2 A14B (720p)}} \\
    \midrule
    \rowcolor{refgray}
    Base & 40 & 524.1 & 1150.0 & 1.0$\times$ & 40.00 & 0.8269 & 0.6258 & 0.6939 & 0.9384 & 0.9534 & 0.9660 & 0.9828 & 0.6650 \\
    \hdashline\noalign{\vskip 2pt}
    Distilled & 4 & \second{26.2} & \second{57.7} & \second{19.9$\times$} & \second{2.01} & \second{0.8156} & \second{0.6389} & \best{0.7127} & \second{0.9330} & \second{0.9481} & \second{0.9278} & \second{0.9679} & \best{0.7900} \\
    + \textbf{C2S} & 4 & \best{8.6} & \best{20.0} & \best{57.5$\times$} & \best{0.70} & \best{0.8362} & \best{0.6453} & \second{0.7054} & \best{0.9458} & \best{0.9547} & \best{0.9549} & \best{0.9811} & \second{0.7750} \\
    \bottomrule
  \end{tabular}}
 \end{table}
 
\subsection{Compatibility of C2S with Feature Caching}
\label{sec:supp_results_caching}
C2S is further compatible with feature caching without additional training.
Table~\ref{tab:supp_compatibility_feature_caching} and Table~\ref{tab:supp_compatibility_feature_caching_video} combine C2S with TeaCache~\cite{liu2025timestep}, MagCache~\cite{ma2026magcache}, and SeaCache~\cite{chung2026seacache} on Ideogram~4 at $4096^2$ and WAN~2.2 A14B at 720p, respectively.
To benefit the most from feature caching, we use discrete resolution stages for C2S in this experiment, with $\mathcal{S}_{\mathrm{sp}}=\{0.25,0.5,1\}$ for images and $\mathcal{S}_{\mathrm{sp}}=\{2/3,1\}$ and $\mathcal{S}_{\mathrm{tm}}=\{0.5,1\}$ for videos, and apply caching within each resolution stage separately, as cached features can only be reused between denoising steps at the same resolution.
We use each caching method with the default settings of its official implementation.
On Ideogram~4, we follow the official image generation settings, with a threshold of $0.6$ for TeaCache, a threshold of $0.24$ with $K=5$ and a retention ratio of $0.1$ for MagCache, and a threshold of $0.3$ for SeaCache.
On WAN~2.2, we follow the official video generation settings, with a threshold of $0.2$ for TeaCache, a threshold of $0.06$ with $K=2$ and a retention ratio of $0.4$ for MagCache, and a threshold of $0.2$ for SeaCache.
The same settings are used with and without C2S.
Adding C2S raises the denoising speedup of the caching methods from $2.6$--$3.0\times$ to $21.5$--$27.7\times$ on Ideogram~4 and from $1.5$--$2.7\times$ to $4.7$--$6.3\times$ on WAN~2.2, beyond the $12.8\times$ and $3.9\times$ that C2S achieves alone in Tables~1 and~2, while maintaining the generation quality of each caching method and of Full-Dense.
Fig.~\ref{fig:supp_qual_caching} shows the corresponding qualitative comparisons, which we discuss in Sec.~\ref{sec:supp_results_qualitative}.

\subsection{Additional Results of Post-training World-action Models with C2S (Figure~7)}
\label{sec:supp_results_posttraining}
\begin{figure}[!t]
  \centering
  \includegraphics[width=\textwidth]{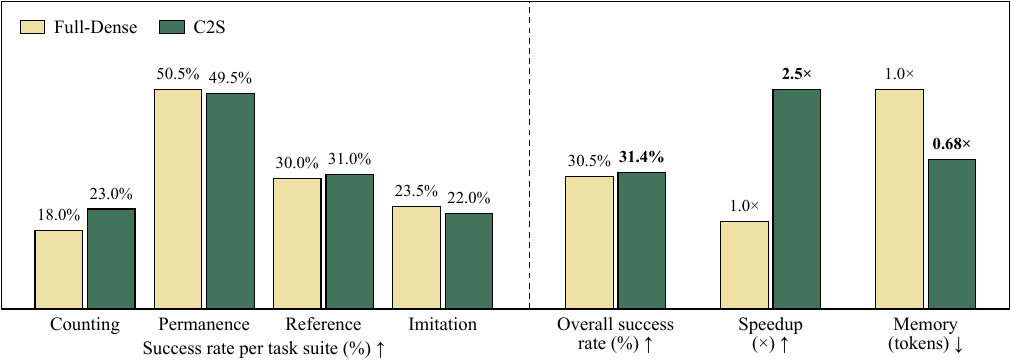}
  \caption{\textbf{Task success rate per task suite on RoboMME~\cite{dai2026robomme} (Extended Figure~7).} \textbf{Left:} success rate of Full-Dense and C2S on each of the four task suites, with 200 episodes per suite. \textbf{Right:} the overall success rate, speedup, and memory tokens from Figure~7.}
  \label{fig:supp_success_per_suite}
\end{figure}

Figure~7 reports the task success rate over all 16 RoboMME tasks.
Fig.~\ref{fig:supp_success_per_suite} breaks it down into the four task suites of RoboMME~\cite{dai2026robomme}, Counting, Permanence, Reference, and Imitation, each with four tasks and 200 evaluation episodes.
C2S stays within 1.5 points of Full-Dense on Permanence, Reference, and Imitation, and is 5.0 points higher on Counting.
C2S is therefore comparable to Full-Dense on each of the four suites and not only on average, while running $2.5\times$ faster and using only 68\% of the Full-Dense memory tokens (Sec.~\ref{sec:supp_evaluation_protocol}).
We include videos generated by LingBot-VA with C2S on RoboMME on the supplementary website (index.html).

\subsection{Extended Ablation Results (Sec.~5.4)}
\label{sec:supp_results_ablations}
\paragraph{Coarse and sparse schedules.}
We ablate C2S with four variants, the three of Sec.~5.4 and C2S (coarse + fixed window), a new variant that differs from C2S only in its attention schedule.
C2S (no attention) keeps the coarse schedule with dense attention, C2S (no resolution) applies the sparse schedule at full resolution, C2S (no schedule) uses a fixed attention window at full resolution, and C2S (coarse + fixed window) keeps the coarse schedule but replaces the sparse schedule with a fixed attention window.
The fixed attention window is set to $2$ times the minimum attention window of C2S for images and $1.5$ times for videos.
Table~\ref{tab:supp_latent_image_main}, Table~\ref{tab:supp_latent_image_2k}, and Table~\ref{tab:supp_latent_video_a14b} compare them with C2S at matched runtime, and Table~\ref{tab:supp_latent_image_flux3_50} at the same 50 denoising steps.

\begin{figure}[p]
  \centering
  \includegraphics[width=\textwidth]{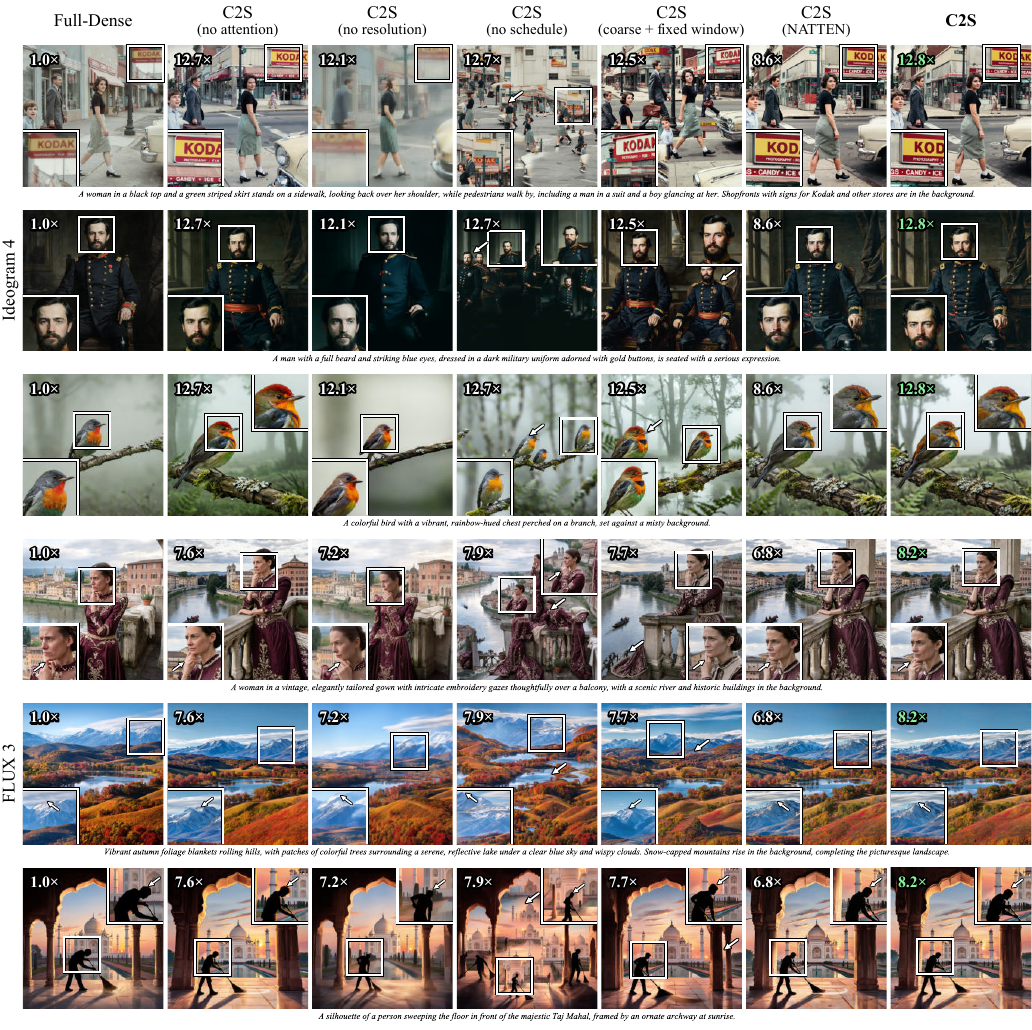}
  \caption{\textbf{Qualitative comparisons of the C2S ablations on Ideogram~4~\cite{ideogram-4-2026} and FLUX~3~\cite{flux3} at $4096^2$.} Each column is one variant of Sec.~\ref{sec:supp_results_ablations} at matched runtime as in Table~\ref{tab:supp_latent_image_main}, except C2S (NATTEN), which uses the same default number of denoising steps as C2S, as in Table~\ref{tab:supp_attention_kernels}, with the speedup over Full-Dense shown in the top-left corner of each image. The corresponding image prompts are included underneath each row. Arrows mark the regions to compare, where some variants show duplicated content, lost details, or artifacts such as extra fingers and ghosting edges. Removing the coarse or the sparse schedule, or fixing the attention window, loses fine details, color contrast, or global structure, while C2S maintains the generation quality of Full-Dense with either attention kernel.}
  \label{fig:supp_qual_ablation}
\end{figure}

At matched runtime, the first three variants must reduce their denoising steps and lose quality, consistent with Sec.~5.4.
At the same number of denoising steps, C2S (no attention) and C2S (no resolution) recover the quality of C2S but take $2.4\times$ and $6.3\times$ longer.
C2S (no schedule), in contrast, remains far below C2S even with all 50 denoising steps, so a fixed attention window at full resolution reduces quality regardless of the number of steps.
C2S (coarse + fixed window) keeps most denoising steps at matched runtime, yet falls below C2S in quality in every setting, which shows that the attention window should follow the sparse schedule and not stay fixed.
Both the coarse and the sparse schedules are therefore needed for high generation quality at high speedups.
As in Sec.~5.4, C2S (no attention) outperforms SPEED~\cite{xiao2026spectral} on most metrics at similar or higher speedups, which also holds at $2048^2$ (Table~\ref{tab:supp_latent_image_2k}), and at the same 50 denoising steps it matches the quality of SPEED while being $1.4\times$ faster (Table~\ref{tab:supp_latent_image_flux3_50}).
This shows the benefit of our spatiotemporal coarse schedule, which needs no predefined resolution stages.
Fig.~\ref{fig:supp_qual_ablation} shows qualitative comparisons of all variants on Ideogram~4 and FLUX~3.
C2S (no attention) and C2S (no resolution) lose fine details or color contrast, and C2S (no schedule) and C2S (coarse + fixed window) duplicate content, as marked by the arrows, while C2S maintains the generation quality of Full-Dense.

\paragraph{Attention kernels.}
Table~\ref{tab:supp_attention_kernels} further compares the two attention kernels of Sec.~\ref{sec:supp_attention_implementation} for image generation.
Although FlashAttention using the 1D window has slightly higher FLOPs, it is $1.5\times$ and $1.2\times$ faster than NATTEN using the 2D window on Ideogram~4 and FLUX~3, respectively, at similar generation quality (Table~\ref{tab:supp_attention_kernels} and Fig.~\ref{fig:supp_qual_ablation}).
As stated in Sec.~\ref{sec:supp_attention_implementation}, we thus use FlashAttention as the attention kernel in all image experiments, including Table~1 and Tables~\ref{tab:supp_latent_image_main},~\ref{tab:supp_latent_image_flux3_50}, and~\ref{tab:supp_latent_image_2k}.

\subsection{Qualitative Results}
\label{sec:supp_results_qualitative}
\begin{figure}[p]
  \centering
  \includegraphics[width=\textwidth]{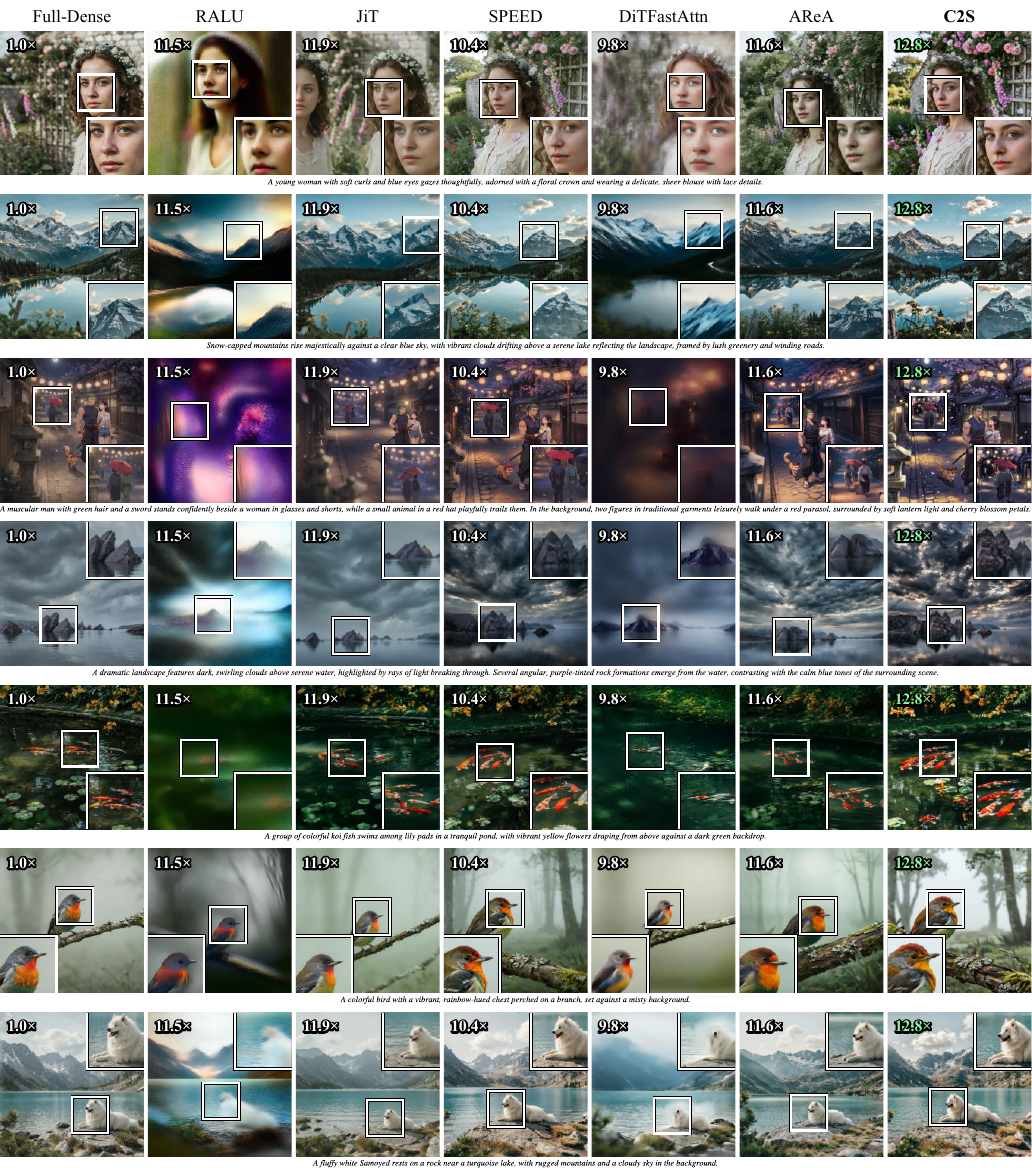}
  \caption{\textbf{Additional qualitative comparisons on Ideogram~4~\cite{ideogram-4-2026} at $4096^2$.} The corresponding image prompts are included underneath each row. Compared with other acceleration baselines at similar wall-clock speedups, C2S consistently generates images with high quality, better color contrast, and sharper details.}
  \label{fig:supp_qual_ideogram}
\end{figure}

\begin{figure}[p]
  \centering
  \includegraphics[width=\textwidth]{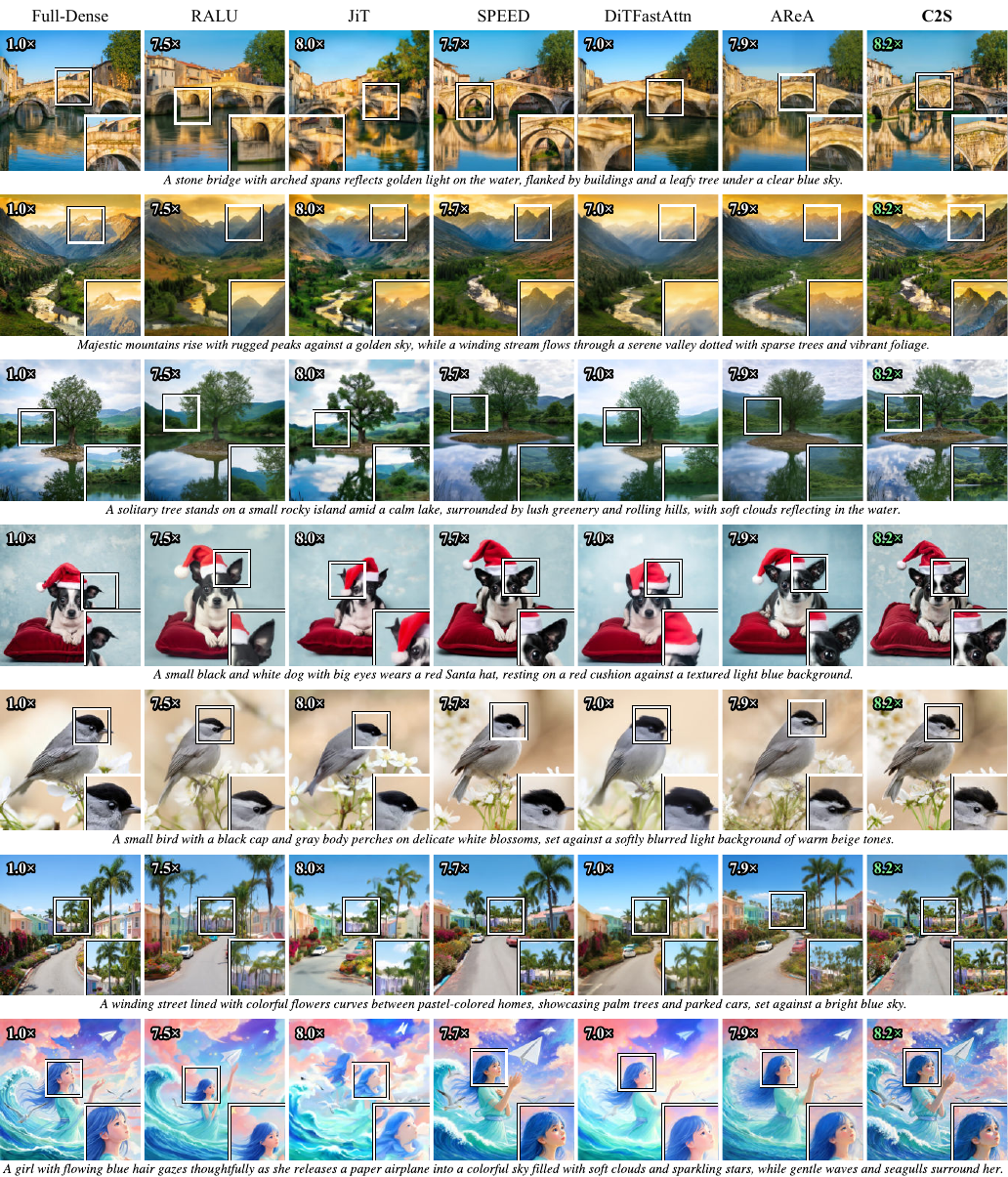}
  \caption{\textbf{Additional qualitative comparisons on FLUX~3~\cite{flux3} at $4096^2$.} The corresponding image prompts are included underneath each row. Compared with other acceleration baselines at similar wall-clock speedups, C2S consistently generates images with high quality, better color contrast, and sharper details.}
  \label{fig:supp_qual_flux3}
\end{figure}

\begin{figure}[p]
  \centering
  \includegraphics[width=\textwidth]{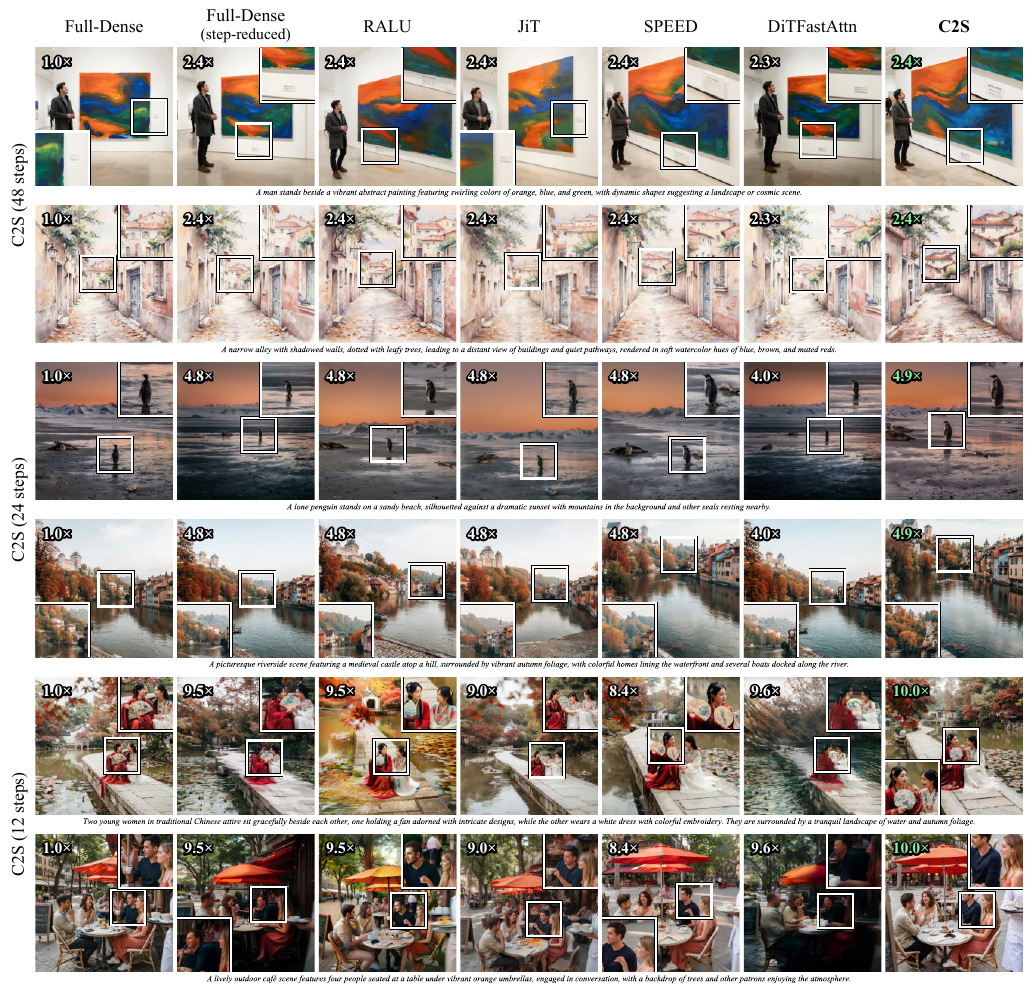}
  \caption{\textbf{Qualitative comparisons on Ideogram~4~\cite{ideogram-4-2026} at $2048^2$.} The corresponding image prompts are included underneath each row. The label on the left of each pair of rows gives the number of denoising steps of C2S, and the baselines are time-matched to C2S as in Table~\ref{tab:supp_latent_image_2k}, with the speedup over Full-Dense shown in the top-left corner of each image. Compared with other acceleration baselines at similar wall-clock speedups, C2S consistently generates images with high quality, better color contrast, and sharper details.}
  \label{fig:supp_qual_ideogram_2k}
\end{figure}

\begin{figure}[p]
  \centering
  \includegraphics[width=\textwidth]{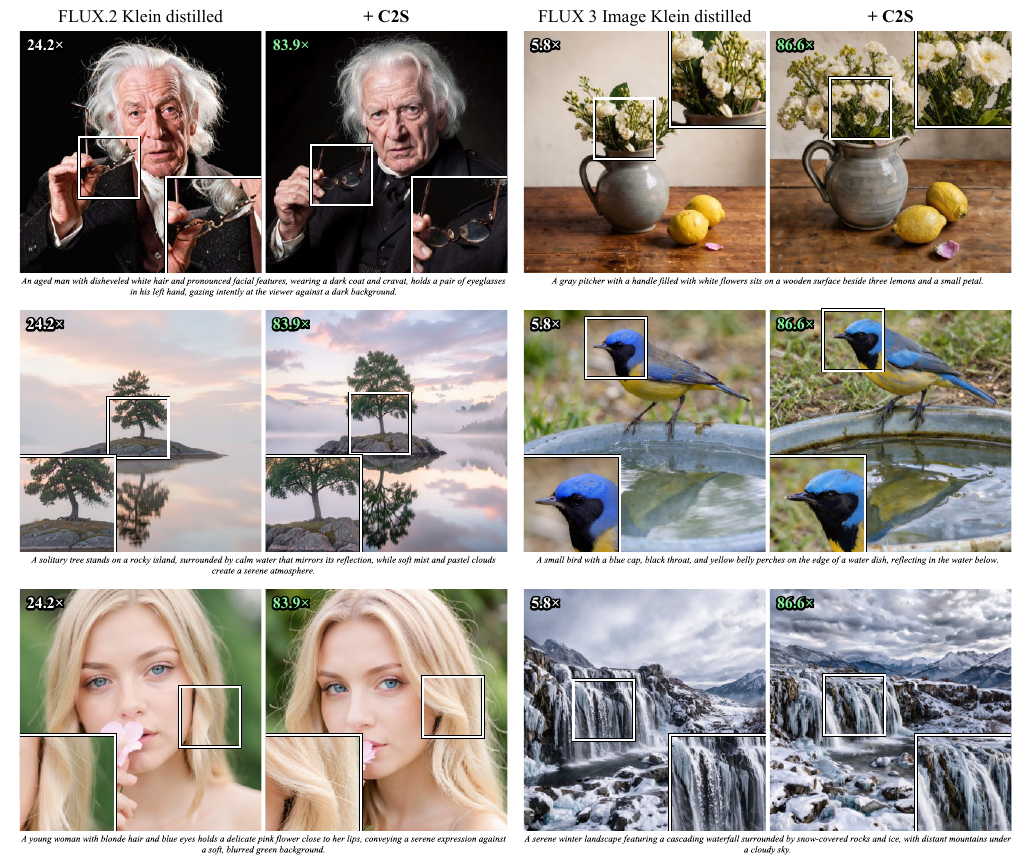}
  \caption{\textbf{Qualitative comparisons of C2S with distillation.} Each pair of columns shows the distilled FLUX.2 Klein~\cite{flux2klein} at $2048^2$ or FLUX~3 Image Klein~\cite{flux3} at $4096^2$ alone and combined with C2S, with the speedup over the base model shown in the top-left corner of each image and the image prompt underneath each pair. C2S further accelerates both distilled models while maintaining their generation quality.}
  \label{fig:supp_qual_distillation}
\end{figure}

\begin{figure}[p]
  \centering
  \includegraphics[width=\textwidth]{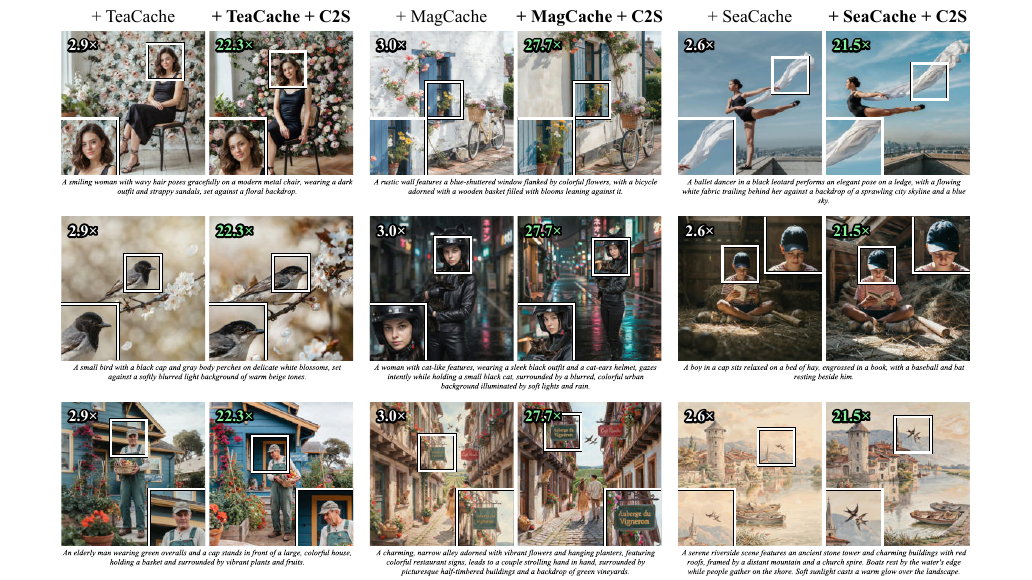}
  \caption{\textbf{Qualitative comparisons of feature caching with and without C2S on Ideogram~4~\cite{ideogram-4-2026} at $4096^2$.} Each pair of columns shows TeaCache~\cite{liu2025timestep}, MagCache~\cite{ma2026magcache}, or SeaCache~\cite{chung2026seacache} alone and combined with C2S, with the speedup over Full-Dense shown in the top-left corner of each image and the image prompt underneath each pair. Adding C2S substantially raises the speedup of each caching method while maintaining its generation quality.}
  \label{fig:supp_qual_caching}
\end{figure}

\paragraph{Extended training-free qualitative results of C2S.}
Figs.~\ref{fig:supp_qual_ideogram} and~\ref{fig:supp_qual_flux3} extend Figure~6 with additional qualitative comparisons on Ideogram~4 and FLUX~3 at $4096^2$, and Fig.~\ref{fig:supp_qual_ideogram_2k} shows Ideogram~4 at $2048^2$ at the three runtime budgets of Table~\ref{tab:supp_latent_image_2k}.
Compared with the other acceleration baselines at similar wall-clock speedups, C2S consistently generates images with high quality, better color contrast, and sharper details.
Fig.~\ref{fig:supp_qual_distillation} shows the distilled FLUX.2 Klein and FLUX~3 Image Klein models alone and combined with C2S, and Fig.~\ref{fig:supp_qual_caching} shows TeaCache, MagCache, and SeaCache on Ideogram~4 alone and combined with C2S.
In both cases, adding C2S raises the speedup while maintaining the generation quality of the distilled models or the caching methods.
Figs.~\ref{fig:supp_qual_video_720p} and~\ref{fig:supp_qual_video_960p} compare the video baselines on WAN~2.2 A14B at 720p and 960p.
In these examples, most baselines generate incorrect motion, incorrect content, or washed-out and blurry frames, while C2S maintains good generation quality with correct motion and sharp details.
We include additional video qualitative results on the supplementary website (index.html).

\begin{figure}[p]
  \centering
  \includegraphics[width=\textwidth]{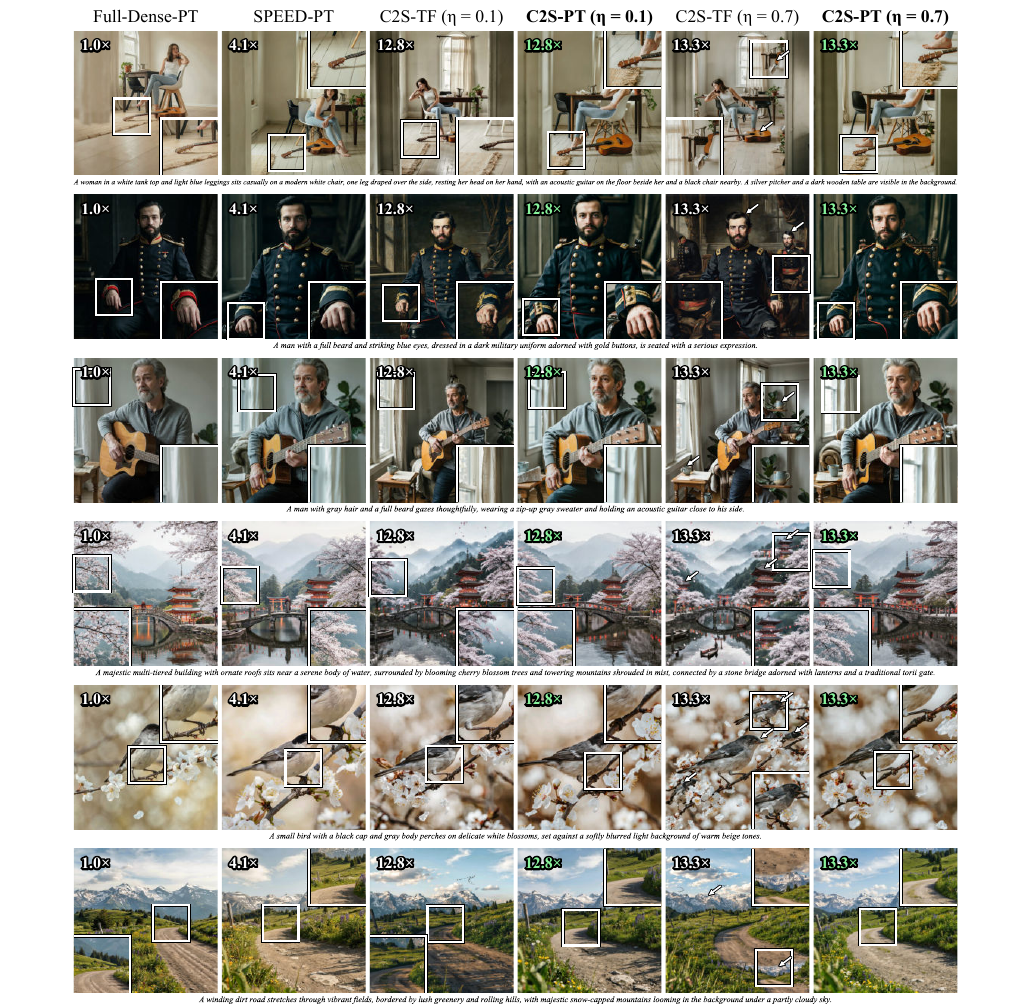}
  \caption{\textbf{Qualitative comparisons of post-training on Ideogram~4~\cite{ideogram-4-2026} at $4096^2$.} Each column is one method of Table~4, where PT and TF denote post-trained and training-free, with the speedup over Full-Dense shown in the top-left corner of each image. The corresponding image prompts are included underneath each row. Post-training C2S improves over training-free C2S at both $\eta=0.1$ and $\eta=0.7$, while being faster than Full-Dense-PT and SPEED-PT. Arrows mark the duplicated objects.}
  \label{fig:supp_qual_posttraining}
\end{figure}

\begin{figure}[p]
  \centering
  \includegraphics[width=\textwidth]{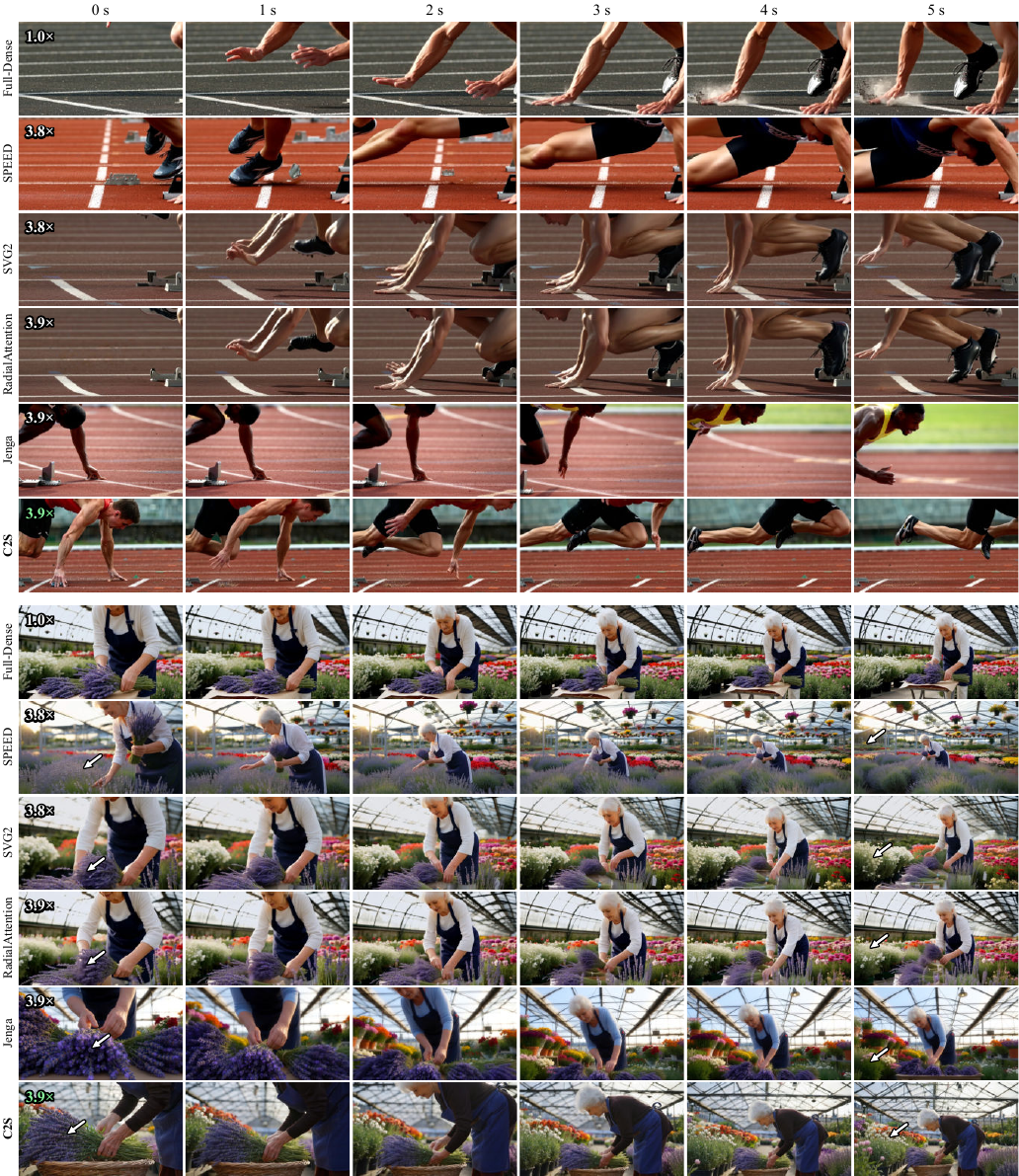}
  \caption{\textbf{Qualitative comparisons on WAN~2.2 A14B~\cite{wan22a14b} at 720p.} Each of the two blocks shows one example, with one method per row and one frame per second from 0 to 5 seconds. The baselines are time-matched to C2S as in Table~\ref{tab:supp_latent_video_a14b}, with the speedup over Full-Dense shown in the top-left corner of the first frame. In the top example, most baselines generate incorrect or reversed motion, while C2S generates correct motion with sharp details. In the bottom example, most baselines generate washed-out or blurry frames, while C2S maintains sharp visual quality. Arrows mark the regions to compare.}
  \label{fig:supp_qual_video_720p}
\end{figure}

\begin{figure}[p]
  \centering
  \includegraphics[width=\textwidth]{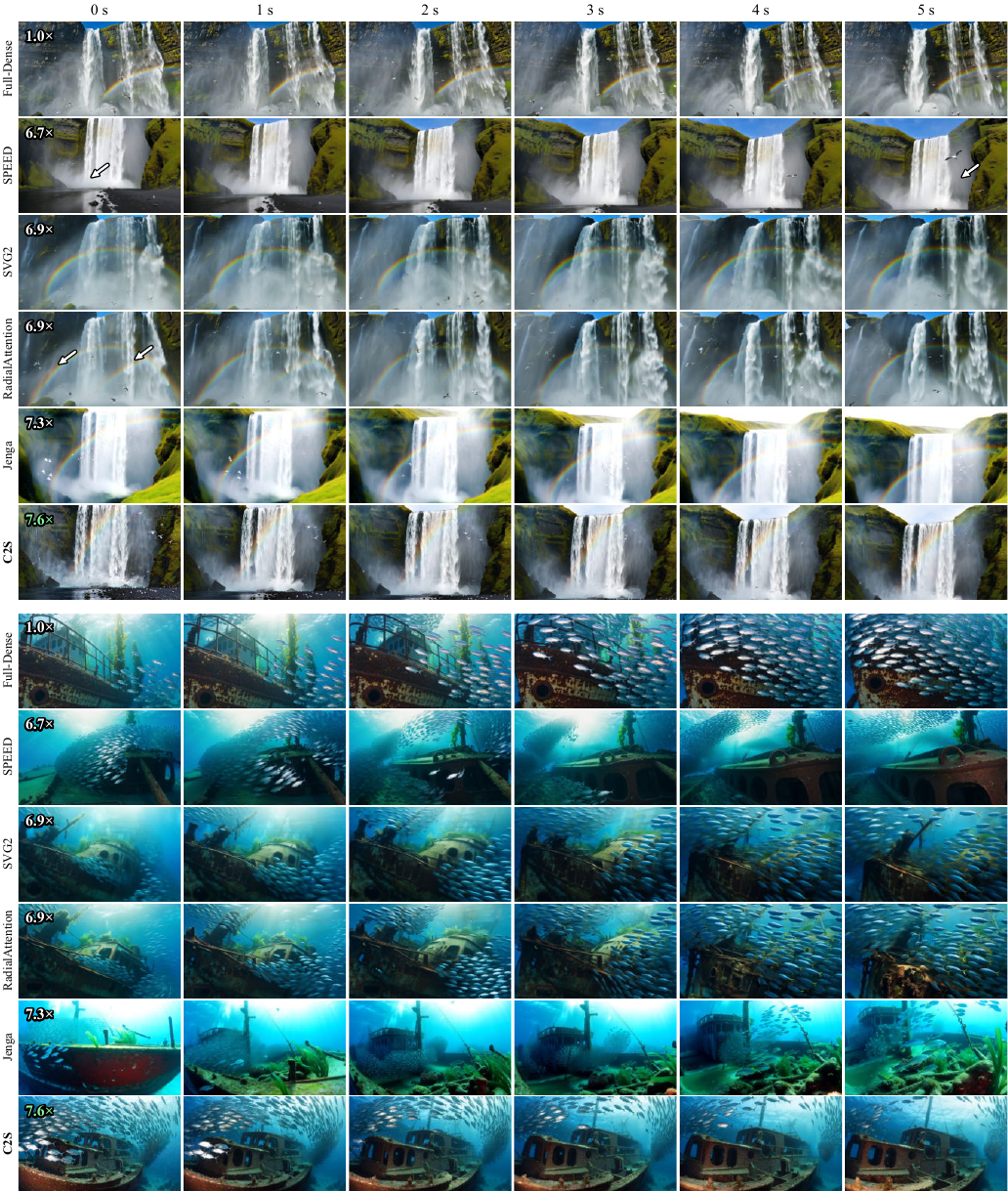}
  \caption{\textbf{Qualitative comparisons on WAN~2.2 A14B~\cite{wan22a14b} at 960p.} Each of the two blocks shows one example, with one method per row and one frame per second from 0 to 5 seconds. The baselines are time-matched to C2S as in Table~\ref{tab:supp_latent_video_a14b}, with the speedup over Full-Dense shown in the top-left corner of the first frame. In the top example, most baselines generate washed-out videos or generate either no rainbow or more than one. C2S maintains good generation quality with sharp details in both examples. Arrows mark the missing or extra rainbows.}
  \label{fig:supp_qual_video_960p}
\end{figure}

\paragraph{C2S post-training qualitative results.}
Fig.~\ref{fig:supp_qual_posttraining} compares the methods of Table~4 on Ideogram~4 at $4096^2$.
Post-training C2S improves over training-free C2S at both $\eta=0.1$ and $\eta=0.7$, while being faster than Full-Dense-PT and SPEED-PT.
At $\eta=0.7$, where training-free C2S loses quality, post-training restores it, consistent with Table~4.
We include additional qualitative results on world-action models on the supplementary website (index.html).
\clearpage
\begin{table}[!htb]
  \centering
  \caption{\textbf{Compatibility with feature caching on Ideogram~4.}
    Each caching method is evaluated with and without C2S.
    Speedup (Spd.) is relative to the 48-step Full-Dense reference
    in Table~\ref{tab:supp_latent_image_main}.
    Steps is the average number of denoising steps actually computed per sample.
    Metrics and highlighting follow Table~1.}
  \label{tab:supp_compatibility_feature_caching}
  \small
  \setlength{\tabcolsep}{4pt}
  \resizebox{\textwidth}{!}{\begin{tabular}{l *{12}{c}}
    \toprule
    Method & Steps & TFLOPs$\downarrow$ & Time (s)$\downarrow$ & Spd.$\uparrow$ & HP3$\uparrow$ & HP2.1$\uparrow$ & IR$\uparrow$ & PS$\uparrow$ & CQA+$\uparrow$ & MSQ$\uparrow$ & VQA$\uparrow$ & CLIP$\uparrow$ \\
      \midrule
    \multicolumn{13}{c}{\textit{Ideogram~4 ($4096{\times}4096$)}} \\
      \midrule
    Full-Dense     & 48 & 373{,}053 & 840.0 & 1.0$\times$ & 11.04 & 0.279 & 0.969 & 22.96 & 0.546 & 42.85 & 0.948 & 33.32 \\
    \midrule
    + TeaCache~\cite{liu2025timestep}                  & 16.0 & \second{126{,}427} & \second{285.1} & \second{2.9$\times$} & \second{10.80} & \second{0.276} & \second{0.961} & \best{22.87} & \second{0.528} & \second{41.78} & \second{0.948} & \best{33.31} \\
    + TeaCache~\cite{liu2025timestep} + \textbf{C2S}   & 17.2 & \best{17{,}783} & \best{37.7} & \best{22.3$\times$} & \best{11.13} & \best{0.284} & \best{0.964} & \second{22.83} & \best{0.594} & \best{45.07} & \best{0.949} & \second{33.14} \\
    \midrule
    + MagCache~\cite{ma2026magcache}                  & 16.0 & \second{126{,}427} & \second{284.7} & \second{3.0$\times$} & \best{10.90} & \best{0.278} & \best{0.957} & \best{22.91} & \second{0.544} & \second{42.57} & \best{0.949} & \best{33.32} \\
    + MagCache~\cite{ma2026magcache} + \textbf{C2S}   & 17.0 & \best{14{,}324} & \best{30.4} & \best{27.7$\times$} & \second{10.76} & \best{0.278} & \second{0.926} & \second{22.70} & \best{0.580} & \best{44.65} & \second{0.948} & \second{33.12} \\
    \midrule
    + SeaCache~\cite{chung2026seacache}                  & 18.0 & \second{141{,}841} & \second{321.3} & \second{2.6$\times$} & \second{11.00} & \second{0.279} & \best{0.963} & \best{22.94} & \second{0.542} & \second{42.66} & \best{0.949} & \best{33.33} \\
    + SeaCache~\cite{chung2026seacache} + \textbf{C2S}  & 20.1 & \best{18{,}706} & \best{39.1} & \best{21.5$\times$} & \best{11.14} & \best{0.284} & \second{0.950} & \second{22.84} & \best{0.591} & \best{44.41} & \second{0.948} & \second{33.11} \\
    \bottomrule
  \end{tabular}}
\end{table} \begin{table}[!htb]
  \centering
  \caption{\textbf{Compatibility with feature caching on WAN~2.2 A14B.}
    Each caching method is evaluated with and without C2S.
    Speedup (Spd.) is relative to the Full-Dense reference with the default 40 denoising steps.
    Steps is the average number of denoising steps actually computed per sample.
    Metrics and highlighting follow Table~2.}
  \label{tab:supp_compatibility_feature_caching_video}
  \small
  \setlength{\tabcolsep}{4pt}
  \resizebox{\textwidth}{!}{\begin{tabular}{l *{12}{c}}
    \toprule
    Method & Steps & PFLOPs$\downarrow$ & Time (s)$\downarrow$ & Spd.$\uparrow$ & Qual.$\uparrow$ & AQ$\uparrow$ & IQ$\uparrow$ & SC$\uparrow$ & BC$\uparrow$ & FL$\uparrow$ & MS$\uparrow$ & DD$\uparrow$ \\
    \midrule
    \multicolumn{13}{c}{\textit{WAN~2.2 A14B 720p ($81{\times}720{\times}1280$)}} \\
    \midrule
    Full-Dense & 40 & 524.1 & 1150.0 & 1.0$\times$ & 0.8269 & 0.6258 & 0.6939 & 0.9384 & 0.9534 & 0.9660 & 0.9828 & 0.6650 \\
    \midrule
    + TeaCache~\cite{liu2025timestep} & 14.0 & \second{184.9} & \second{425.6} & \second{2.7$\times$} & \best{0.8209} & \second{0.6193} & \second{0.6561} & \second{0.9366} & \best{0.9538} & \best{0.9706} & \best{0.9834} & \best{0.6500} \\
    + TeaCache~\cite{liu2025timestep} + \textbf{C2S} & 15.0 & \best{77.4} & \best{183.1} & \best{6.3$\times$} & \best{0.8209} & \best{0.6200} & \best{0.6765} & \best{0.9367} & \second{0.9516} & \second{0.9676} & \second{0.9812} & \second{0.6450} \\
    \midrule
    + MagCache~\cite{ma2026magcache} & 26.0 & \second{341.5} & \second{759.3} & \second{1.5$\times$} & \best{0.8271} & \best{0.6249} & \second{0.6887} & \best{0.9387} & \best{0.9544} & \second{0.9675} & \second{0.9833} & \best{0.6650} \\
    + MagCache~\cite{ma2026magcache} + \textbf{C2S} & 27.0 & \best{105.0} & \best{244.2} & \best{4.7$\times$} & \second{0.8269} & \second{0.6212} & \best{0.6943} & \second{0.9362} & \second{0.9540} & \best{0.9700} & \best{0.9836} & \second{0.6500} \\
    \midrule
    + SeaCache~\cite{chung2026seacache} & 26.5 & \second{347.3} & \second{775.6} & \second{1.5$\times$} & \second{0.8268} & \best{0.6234} & \second{0.6884} & \second{0.9386} & \best{0.9544} & \second{0.9675} & \second{0.9833} & \best{0.6650} \\
    + SeaCache~\cite{chung2026seacache} + \textbf{C2S} & 27.8 & \best{102.8} & \best{234.8} & \best{4.9$\times$} & \best{0.8282} & \second{0.6226} & \best{0.6961} & \best{0.9396} & \second{0.9541} & \best{0.9695} & \best{0.9835} & \second{0.6550} \\
    \bottomrule
  \end{tabular}}
\end{table}
 \begin{table}[!htb]
  \centering
  \caption{\textbf{Ablation of the attention kernel for image generation.} C2S uses the same coarse and sparse schedules with either the 1D sliding window of FlashAttention~\cite{dao2022flashattention} or the 2D window of NATTEN~\cite{hassani2026generalized}. Speedup (Spd.) is relative to Full-Dense in Table~\ref{tab:supp_latent_image_main}, and the better result of each pair is highlighted.}
  \label{tab:supp_attention_kernels}
  \small
  \setlength{\tabcolsep}{4pt}
  \resizebox{\textwidth}{!}{\begin{tabular}{l *{12}{c}}
    \toprule
    Method & Steps & TFLOPs$\downarrow$ & Time (s)$\downarrow$ & Spd.$\uparrow$ & HP3$\uparrow$ & HP2.1$\uparrow$ & IR$\uparrow$ & PS$\uparrow$ & CQA+$\uparrow$ & MSQ$\uparrow$ & VQA$\uparrow$ & CLIP$\uparrow$ \\
    \midrule
    \multicolumn{13}{c}{\textit{Ideogram~4 ($4096{\times}4096$)}} \\
    \midrule
    \textbf{C2S} (FlashAttention) & 48 & \second{31{,}351} & \best{65.6} & \best{12.8$\times$} & \best{11.08} & \best{0.286} & \second{0.960} & \best{22.76} & \best{0.602} & \second{45.68} & \second{0.947} & \best{32.92} \\
    C2S (NATTEN) & 48 & \best{31{,}150} & \second{97.5} & \second{8.6$\times$} & \second{11.05} & \second{0.285} & \best{0.962} & \second{22.74} & \second{0.600} & \best{46.08} & \best{0.948} & \second{32.89} \\
    \midrule
    \multicolumn{13}{c}{\textit{FLUX~3 ($4096{\times}4096$)}} \\
    \midrule
    \textbf{C2S} (FlashAttention) & 50 & \second{22{,}432} & \best{19.0} & \best{8.2$\times$} & \second{11.55} & \second{0.307} & \best{1.394} & \best{22.98} & \second{0.654} & \best{42.21} & \best{0.959} & \second{34.80} \\
    C2S (NATTEN) & 50 & \best{20{,}606} & \second{23.0} & \second{6.8$\times$} & \best{11.56} & \best{0.308} & \second{1.386} & \second{22.96} & \best{0.659} & \second{42.02} & \best{0.959} & \best{34.81} \\
    \bottomrule
  \end{tabular}}
\end{table}
 

\end{document}